\documentclass{article}

\usepackage{microtype}
\usepackage{graphicx}
\usepackage{subcaption}
\usepackage{booktabs} 

\usepackage{hyperref}

\usepackage{xcolor}
\definecolor{RevisionBlue}{RGB}{0,72,153}
\newif\ifshowrevisions
\showrevisionsfalse
\newcommand{\rev}[1]{\ifshowrevisions\textcolor{RevisionBlue}{#1}\else#1\fi}

\AtBeginDocument{\pdfstringdefDisableCommands{\def\rev#1{#1}}}

\usepackage[accepted]{icml2027}

\usepackage{amsmath}
\usepackage{amssymb}
\usepackage{mathtools}
\usepackage{amsthm}

\usepackage[capitalize,noabbrev]{cleveref}

\theoremstyle{plain}

\theoremstyle{definition}

\theoremstyle{remark}

\usepackage[textsize=tiny]{todonotes}

\icmltitlerunning{GUST: Graph-Guided Continual Adaptation of Weather and Climate Foundation Models}

\begin{document}

\twocolumn[
  \icmltitle{GUST: Graph-Guided Continual Adaptation of Weather and Climate Foundation Models}







    \begin{icmlauthorlist}
    \icmlauthor{Qisheng Xu}{nudt}
    \icmlauthor{Liyuan Wang}{thu}
    \icmlauthor{Kanglei Zhou}{thu}
    \icmlauthor{Ming Feng}{nudt}
    \icmlauthor{Yutao Dou}{hnu}
    \icmlauthor{Huaimin Wang}{nudt}
    \icmlauthor{Kele Xu}{nudt}
  \end{icmlauthorlist}

  \icmlaffiliation{nudt}{National University of Defense Technology, Changsha, China}
  \icmlaffiliation{thu}{Tsinghua University, Beijing, China}
  \icmlaffiliation{hnu}{Hunan University, Changsha, China}

  \icmlcorrespondingauthor{Liyuan Wang}{wly19@tsinghua.org.cn}
  \icmlcorrespondingauthor{Kele Xu}{kele.xu@ieee.org}

  \icmlkeywords{Machine Learning, ICML}

  \vskip 0.3in
]



\printAffiliationsAndNotice{}  

\begin{abstract}
  Weather and climate foundation models must accommodate evolving prediction needs, yet existing adaptation typically assumes a static lifecycle in which each task is learned independently from the same pretrained checkpoint. We systematically investigate continual learning (CL) under sequential access to task data across three settings: variable CL expands atmospheric targets, regional CL extends geographical coverage, and climate-projection CL introduces new response objectives. We find that forgetting is strongly scenario-dependent. Direct sequential adaptation remains effective under compatible task shifts but severely degrades earlier capabilities when prediction objectives change. Cross-task transfer is also uneven and directional. Motivated by these findings, we propose Graph-guided Update Selection and Transfer (\textbf{GUST}), which stores acquired knowledge in frozen low-rank adapters and selectively composes their updates through a temporally ordered task graph guided by structured relations, learned task geometry, and online transfer feedback. GUST achieves the strongest overall acquisition-retention trade-off among CL methods. In variable CL, it obtains an average relative wRMSE of 1.10 and reduces relative forgetting from 39.55\% to 9.67\%. In regional CL, it achieves a relative wRMSE of 1.04 and a mean 6.03\% relative wRMSE increase across the five previously acquired regions. In climate-projection CL, it achieves the lowest oracle-normalized error among continual-learning methods on all four metrics. These results identify when dedicated CL is necessary and provide an effective avenue for long-term evolution of weather and climate foundation models.
\end{abstract}

\section{Introduction}

Data-driven weather and climate modeling is advancing from high-performing task-specific systems toward general-purpose foundation models~\cite{chen2023foundation}. GraphCast~\citep{lam2023graphcast}, Pangu-Weather~\citep{bi2023pangu}, and GenCast~\citep{price2025gencast} have achieved competitive performance in global medium-range forecasting. ClimaX~\citep{nguyen2023climax} and Aurora~\citep{bodnar2025aurora} learn reusable representations across variables, resolutions, datasets, and prediction tasks, while NeuralGCM~\citep{kochkov2024neuralgcm} integrates learned components with physical dynamics. Despite this progress, these models are developed under a \emph{static} lifecycle, in which each downstream task is adapted independently from the same pretrained checkpoint. In practice, their operating scope can expand as new variables become available, forecasting services extend to new geographical regions, and climate studies introduce new response targets. Retraining on accumulated data becomes increasingly costly, while maintaining a finetuned model for each task limits cross-task knowledge reuse and incurs growing storage costs. A shared foundation model that can continually acquire, preserve, and reuse capabilities is therefore important for scalable long-term deployment. 

We study continual learning (CL) of weather and climate foundation models across three representative forms of task expansion. In \emph{variable CL}, the model sequentially acquires new atmospheric prediction targets. In \emph{regional CL}, it extends a fixed set of prediction capabilities across geographical domains. In \emph{climate-projection CL}, it acquires new climate-response targets. At each stage, only data from the current task are available, and the model is evaluated on all tasks encountered. By varying the atmospheric target, spatial domain, or climate-response target under a common sequential protocol, these settings capture complementary ways in which the capabilities of a foundation model may evolve. They allow us to address a basic but underexplored question: \emph{when is direct sequential adaptation sufficient, and when is a dedicated CL mechanism required?}

Our empirical investigation shows that forgetting depends strongly on how the task evolves. Under compatible task shifts, sequential adaptation causes little degradation and remains a simple, competitive solution. When incoming tasks change the prediction target and require distinct representations, however, the same strategy substantially overwrites acquired capabilities. Historical tasks can also support new ones, but such transfer is uneven and directional. Related variables, regions, or climate responses may share useful predictive structure, whereas indiscriminate reuse can introduce interference. These findings distinguish settings in which direct adaptation is sufficient from those requiring explicit knowledge protection, and establish two complementary objectives for the challenging regimes: stable retention and selective transfer.

Motivated by these findings, we propose Graph-guided Update Selection and Transfer (\textbf{GUST}), a parameter-efficient framework that addresses both objectives. Each task is represented by a lightweight low-rank adapter that is frozen after acquisition. GUST organizes the stored adapters into a temporally ordered directed task graph, where each edge models the potential contribution of a historical adapter to the current task. Edge weights integrate structured task relations, learned task geometry, and online estimates of transfer utility and interference. For each incoming task, GUST learns a new adapter and selectively composes historical updates, promoting beneficial sources while suppressing irrelevant or conflicting ones. By decoupling stable knowledge storage from adaptive knowledge reuse, GUST supports continual capability expansion with controlled parameter growth and without replaying historical data.

We evaluate GUST across all three settings on weather forecasting and climate projection benchmarks, comparing it with sequential finetuning, independent task adapters, offline joint training, and representative CL methods. GUST achieves the best overall balance between acquisition and retention among continual methods. In variable CL, it obtains an average relative wRMSE of 1.10 and reduces relative forgetting from 39.55\% to 9.67\%. In regional CL, it achieves a relative wRMSE of 1.04 and an average ACC of 0.55, with a mean 6.03\% relative wRMSE increase across the five previously acquired regions. In climate-projection CL, it achieves the lowest oracle-normalized error among continual-learning methods on all four metrics. Ablation studies confirm that these gains extend beyond parameter isolation, while routing analyses reveal structured and directional knowledge transfer across tasks.

Our contributions are fourfold. (1) We formulate CL for weather and climate foundation models across atmospheric variables, geographical regions, and climate-response targets. (2) We reveal scenario-dependent forgetting and directional transfer, distinguishing when direct adaptation suffices from when explicit protection and reuse are needed. (3) We introduce GUST, which organizes frozen task adapters into a temporally ordered task graph and selectively composes historical updates using task relations and online feedback. (4) Extensive experiments show that GUST achieves the best overall balance between acquisition and retention among CL methods, substantially reducing forgetting while revealing interpretable cross-task transfer.

\section{Related Work}
\label{sec:related}

\paragraph{Weather and climate foundation models.}
Data-driven weather and climate modeling has developed along two complementary directions. One focuses on specialized global forecasting systems based on spectral operators, three-dimensional architectures, graph representations, and probabilistic generative modeling~\citep{kurth2023fourcastnet,bi2023pangu,lam2023graphcast,price2025gencast}. Collectively, these systems have improved the accuracy and efficiency of medium-range forecasting and extended deterministic prediction to probabilistic ensembles. The other develops general-purpose models pretrained across heterogeneous variables, resolutions, datasets, and prediction domains, enabling transfer across Earth-system applications~\citep{nguyen2023climax,schmude2024prithvi,bodnar2025aurora}. Related efforts couple learned components with differentiable physical dynamics~\citep{kochkov2024neuralgcm} and provide standardized benchmarks for climate emulation and projection~\citep{watsonparris2022climatebench,kaltenborn2023climateset}. Despite their broader applicability, these models are typically evaluated through static pretraining followed by independent adaptation to individual tasks. Their sequential expansion across atmospheric variables, geographical regions, and climate-response targets remains underexplored.

\paragraph{Continual learning with foundation models.}
Continual learning mitigates catastrophic forgetting through several complementary strategies. Classical methods regularize parameters important to previous tasks, distill earlier model predictions, or replay representative samples~\citep{kirkpatrick2017ewc,li2016lwf,rebuffi2017icarl}. With foundation models, increasing attention has shifted toward freezing the pretrained backbone and adapting lightweight task-dependent parameters. Prompt-based methods retrieve or compose learned prompts for incoming samples~\citep{wang2022l2p,wang2022dualprompt,smith2023codaprompt}, while adapter-based methods isolate task updates in expandable subspaces or low-rank components to reduce interference and control parameter growth~\citep{zhou2024expandable,liang2024inflora,wu2025sd}. These approaches have been studied primarily in class-incremental vision and language settings, where tasks are defined by label-space or data-distribution shifts. Their behavior across distinct forms of scientific task expansion remains unclear, and existing methods provide limited mechanisms for exploiting structured and directional relationships among atmospheric variables, spatial domains, and climate responses. Our work addresses these gaps by jointly characterizing three forms of CL and guiding replay-free knowledge reuse through structured task relations, learned task geometry, and online transfer feedback.

\section{Preliminaries}
\label{sec:preliminaries}
In this section, we first describe the problem formulation for continual adaptation of weather and climate foundation models, and then present an in-depth empirical investigation.

\begin{figure*}[t]
\vspace{-0.2cm}
    \centering
    \includegraphics[width=\linewidth]{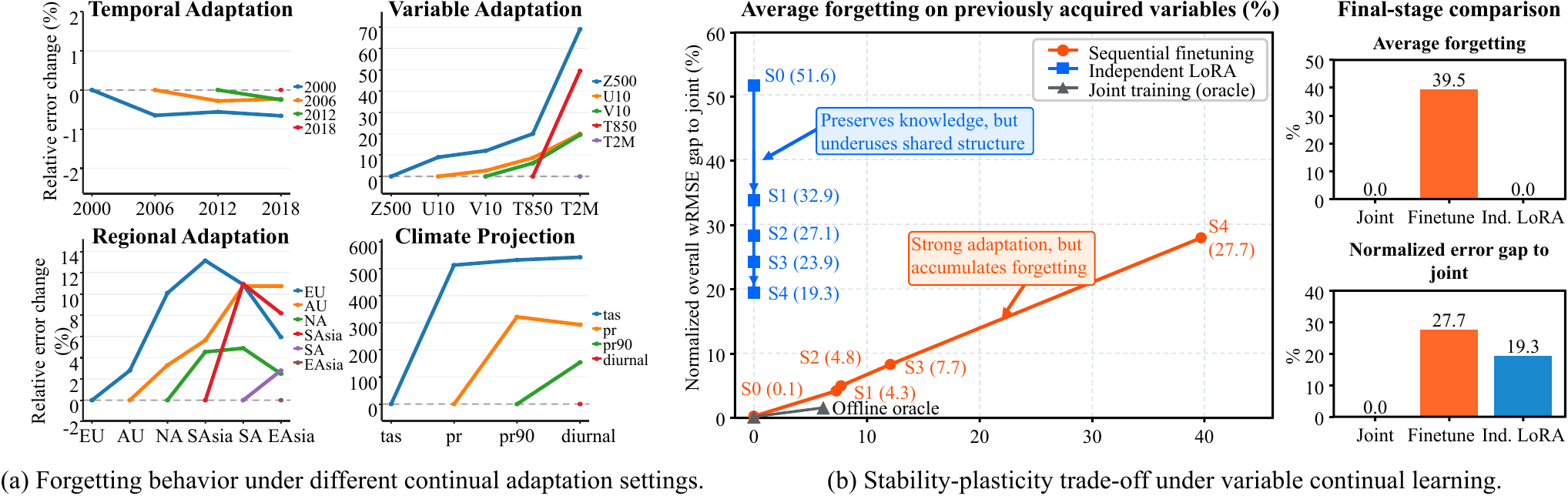}
\caption{
\textbf{Empirical investigation of CL in weather and climate foundation models.}
\textbf{(a)} Forgetting across temporal, regional, variable, and climate-projection adaptation, revealing strong scenario dependence.
\textbf{(b)} Stability-plasticity trade-off in variable CL. Parameter isolation eliminates forgetting but leaves a substantial gap to joint training, motivating selective knowledge reuse.
}
    \label{fig:empirical_investigation}
\end{figure*}

\subsection{Problem Formulation}
\label{sec:problem}

\paragraph{Weather and climate prediction.}
We consider foundation models that support prediction tasks with different targets and spatial domains. Let $\mathcal T_k$ denote the $k$-th task and $\mathcal D_k=\{(\mathcal X_i^{(k)},\mathcal Y_i^{(k)})\}_{i=1}^{n_k}$ its training set, where $\mathcal X_i^{(k)}$ and $\mathcal Y_i^{(k)}$ are the input and target fields. Given $\mathcal X$, a model with parameters $\theta$ produces $\widehat{\mathcal Y}=f_\theta(\mathcal X;\mathcal T_k)$, where $\mathcal T_k$ specifies the prediction family, target, and spatial domain but need not be explicitly encoded as model input. We denote a weather forecasting task by $\mathcal T^{\mathrm{WF}}(\mathcal V,\Omega)$, where $\mathcal V$ is the target-variable set and $\Omega$ the spatial domain. Its input contains recent atmospheric states and its target contains future values of $\mathcal V$ over $\Omega$. We denote a climate-projection task by $\mathcal T^{\mathrm{CP}}(r,\Omega)$, where the input contains external forcing trajectories and $r$ is the resulting climate-response target. Other configurations, including input variables, forecast horizons, forcing channels, and spatial resolution, remain fixed within each scenario and are omitted. 

\paragraph{Continual adaptation.}
We consider a sequence of tasks $\mathcal T_1,\ldots,\mathcal T_K$ that arrive over time. At stage $k$, the learner accesses only $\mathcal D_k$ and the state retained from previous stages, without replaying historical raw data. Full-parameter tuning repeatedly modifies the pretrained parameters $\theta_0$, which is computationally expensive and can overwrite shared representations. We instead focus on parameter-efficient adaptation, which freezes $\theta_0$ and introduces lightweight parameters $\Delta\theta_k$ for task $\mathcal T_k$, as specified in Sec.~\ref{sec:method}. After each stage, the model is evaluated on the current and all previously observed tasks, requiring it to acquire new capabilities, retain earlier ones, and exploit transferable knowledge. Independent adaptation and offline joint training serve as references for task isolation and unrestricted data access, respectively.

\paragraph{Continual-learning scenarios.}
We instantiate three task sequences by varying one component of weather or climate prediction. In \emph{variable CL}, $\mathcal T_k=\mathcal T^{\mathrm{WF}}(\{v_k\},\Omega)$, so the model acquires atmospheric variables $v_1,\ldots,v_K$ over a fixed domain; these variables are physically coupled but may require distinct representations. In \emph{regional CL}, $\mathcal T_k=\mathcal T^{\mathrm{WF}}(\mathcal V,\Omega_k)$, so a fixed variable set is predicted across geographical domains $\Omega_1,\ldots,\Omega_K$ that differ in regional climatology and data distribution. In \emph{climate-projection CL}, $\mathcal T_k=\mathcal T^{\mathrm{CP}}(r_k,\Omega)$, so the model acquires climate-response targets $r_1,\ldots,r_K$ under fixed forcings and spatial domain; these targets share forcing mechanisms but exhibit different responses. The three scenarios therefore capture continual changes in atmospheric targets, geographical domains, and climate-response mappings under a sequential protocol.

\subsection{Empirical Investigation}
\label{sec:empirical_investigation}

Before introducing our method, we empirically examine how weather and climate foundation models behave under different forms of sequential adaptation. We focus on two questions: how the form of task evolution affects forgetting, and whether retaining previous capabilities is sufficient for effective continual adaptation.

\paragraph{Forgetting depends on the form of task evolution.}
Using the relative forgetting metric defined in Sec.~\ref{sec:experimental_setup}, we investigate how task evolution affects knowledge retention. Besides the three scenarios in Sec.~\ref{sec:problem}, we include temporal adaptation as a diagnostic reference, in which the prediction target and spatial domain remain fixed while successive training sets are ordered chronologically. Fig.~\ref{fig:empirical_investigation}(a) reveals markedly different forgetting behavior across scenarios. Temporal adaptation causes little degradation and sometimes improves earlier tasks, while regional adaptation produces moderate interference. Changing prediction targets is substantially more disruptive: the relative error on early tasks reaches approximately $70\%$ in variable CL and exceeds $500\%$ in climate-projection CL. The severity of forgetting is therefore not determined by sequential optimization alone. It also depends on the structural compatibility of successive tasks and the predictive representations they require.

\paragraph{Retention alone is insufficient for effective adaptation.}
We next use variable CL to examine whether eliminating interference is sufficient. Fig.~\ref{fig:empirical_investigation}(b) compares sequential finetuning, independent LoRA adapters, and offline joint training. Sequential finetuning readily adapts to incoming variables through shared parameters but progressively overwrites earlier capabilities. At the final stage, it incurs $39.5\%$ average forgetting and a $27.7\%$ normalized wRMSE gap to joint training. Independent adapters eliminate measured forgetting by isolating task-specific updates, but still exhibit a $19.3\%$ gap to the joint-training oracle. 
This contrast separates two complementary objectives: parameter isolation preserves acquired capabilities, while knowledge sharing is needed to exploit predictive structure across tasks. Effective continual adaptation must therefore protect historical knowledge while selectively transferring useful information to incoming tasks.

\section{Method}
\label{sec:method}

The preceding analysis identifies two complementary requirements for continual adaptation: preserving acquired capabilities and transferring useful knowledge across tasks. Shared updates enable transfer but risk overwriting previous capabilities, while independent adapters prevent interference but leave cross-task structure underexploited. We address this tension with Graph-guided Update Selection and Transfer (\textbf{GUST}), which separates stable knowledge storage from adaptive knowledge reuse. GUST stores each acquired task as a frozen low-rank adapter and organizes the stored adapters into a temporally ordered directed graph. For each incoming task, the graph selects and composes historical updates using structured task relations, learned task geometry, and online estimates of transfer utility and interference. Graph propagation further enables direct and multi-hop transfer without replaying historical data.
Following the formulation in Sec.~\ref{sec:problem}, we use variable CL as the running example. The same storage, routing, and composition procedures apply to regional and climate-projection CL, with scenario-specific task descriptors and relation priors.

\begin{figure*}[t]
    \centering
    \vspace{-0.2cm}
    \includegraphics[width=\linewidth]{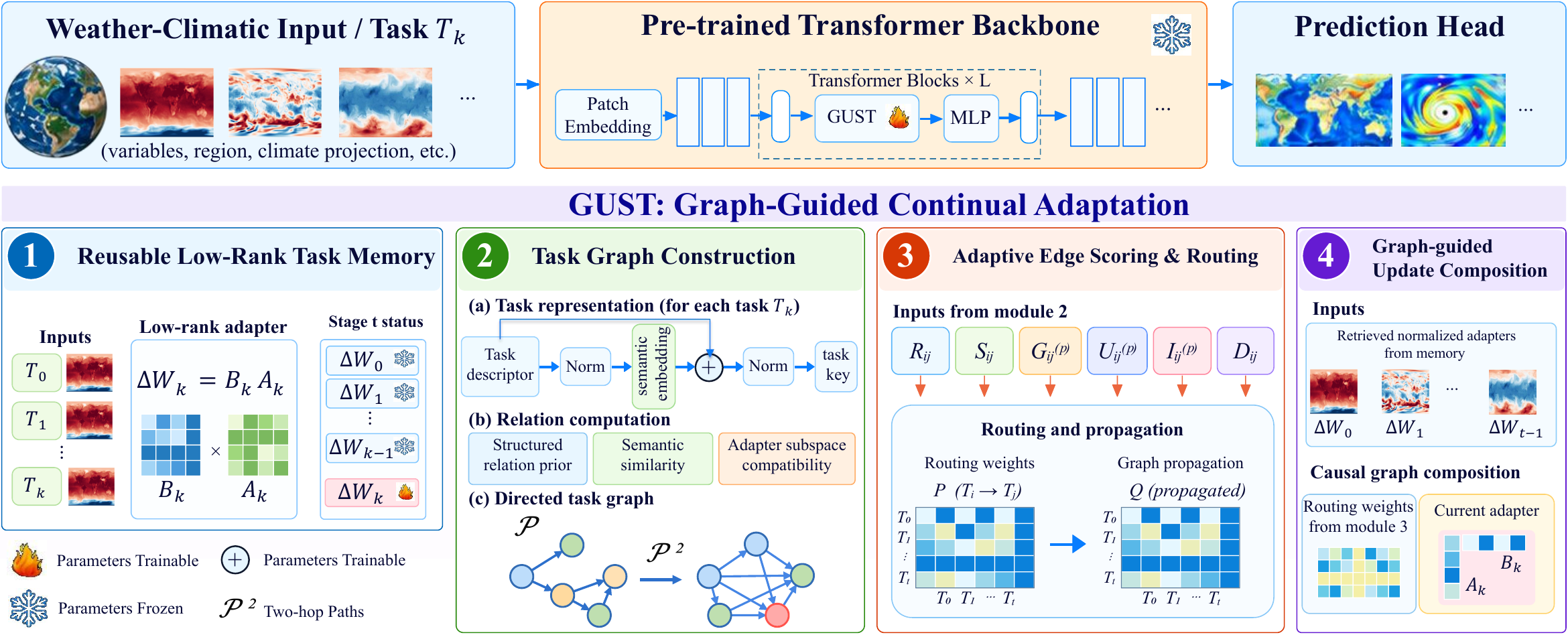}
    \vspace{-0.2cm}
\caption{
\textbf{Overview of GUST.}
GUST stores acquired tasks as frozen low-rank adapters, organizes them into a directed task graph, and scores transfer edges using structured relations, learned task geometry, and online feedback. Graph propagation then composes selected historical adapters with the current update, which is applied to the frozen backbone without replaying historical data.
}
    \label{fig:framework}
\end{figure*}

\subsection{Reusable Low-Rank Task Memory}
\label{sec:task_memory}

To preserve task-specific knowledge without modifying the pretrained representation, GUST stores each acquired task as a lightweight low-rank adapter. Let $\mathcal P$ denote the set of adapted linear projections, and let $W_0^{(p)}\in\mathbb R^{d_{\mathrm{out}}\times d_{\mathrm{in}}}$ be the frozen pretrained weight of projection $p\in\mathcal P$. GUST instantiates the lightweight parameters $\Delta\theta_k$ introduced in Sec.~\ref{sec:problem} using
\begin{equation}
\Delta W_k^{(p)}=B_k^{(p)}A_k^{(p)},
\label{eq:gust-lora}
\end{equation}
where $B_k^{(p)}\in\mathbb R^{d_{\mathrm{out}}\times r_{\mathrm L}}$ and $A_k^{(p)}\in\mathbb R^{r_{\mathrm L}\times d_{\mathrm{in}}}$ are trainable factors, with $r_{\mathrm L}\ll\min(d_{\mathrm{in}},d_{\mathrm{out}})$. The complete adapter for task $\mathcal T_k$ is $\Delta\theta_k=\{\Delta W_k^{(p)}\}_{p\in\mathcal P}$.

At stage $k$, the pretrained backbone and all historical adapters remain frozen, while $\Delta\theta_k$ and a task-specific prediction head $h_k$ are optimized on $\mathcal D_k$ together with the routing components in Sec.~\ref{sec:routing}. Once task $\mathcal T_k$ is acquired, its adapter and prediction head are frozen and added to the task memory, preventing subsequent stages from overwriting the stored parameters. Independent adaptation uses each adapter only for its originating task. GUST instead retains historical adapters as candidate knowledge sources and selectively combines them through the task graph in Sec.~\ref{sec:task_graph}. The memory therefore grows by one low-rank adapter and one task-specific prediction head per task and stores no historical examples.

\subsection{Structured and Adaptive Task Graph}
\label{sec:task_graph}

GUST organizes the stored adapters into a temporally ordered directed graph. At stage $k$, each observed task $\mathcal T_i$, where $i\leq k$, forms a node associated with its adapter $\Delta\theta_i$ and task key $\mathbf z_i$. An edge $j\rightarrow i$, where $j<i$, represents potential transfer from source task $\mathcal T_j$ to recipient task $\mathcal T_i$. The edge direction encodes task-acquisition order only: it indicates that task $j$ is observed before task $i$ and does not imply causal identification or causal inference. Because semantic similarity does not guarantee positive transfer, GUST characterizes each candidate edge using both structured domain knowledge and adaptive task geometry.

\paragraph{Structured task relation.}
Weather and climate tasks exhibit known dependencies across atmospheric variables, geographical regions, and climate responses. We encode these dependencies using a directed prior $R_{ij}\in[0,1]$, where a larger value indicates greater prior relevance of task $\mathcal T_j$ to task $\mathcal T_i$. For variable CL, $R_{ij}$ combines physical coupling and statistical association between variables. For regional CL, it reflects geographical and climatological similarity. For climate-projection CL, it captures relationships among response targets under shared forcings. These relations are computed when tasks are observed and retained as lightweight metadata, requiring no replay of historical data. Their scenario-specific construction is detailed in Appendix~\ref{app:task-relations}.

\paragraph{Adaptive task geometry.}
Structured relations provide an interpretable prior but may not capture all transferable structure represented by the pretrained model. We therefore embed each task in a shared key space:
\begin{equation}
\mathbf z_i=\operatorname{Norm}\!\left(e(\mathcal T_i)+\mathbf d_i\right),
\label{eq:gust-geometry}
\end{equation}
where $e(\mathcal T_i)$ is a fixed embedding of the task descriptor, $\mathbf d_i$ is a learnable residual initialized to zero, and $\operatorname{Norm}(\cdot)$ denotes $\ell_2$ normalization. Among the task keys, only the residual $\mathbf d_i$ of the current task is optimized at stage $i$; the resulting key is frozen after acquisition. The geometric compatibility between recipient $\mathcal T_i$ and source $\mathcal T_j$ is
$S_{ij}=\mathbf z_i^\top\mathbf z_j$.
The structured prior $R_{ij}$ and learned compatibility $S_{ij}$ provide complementary evidence of potential transfer. The routing mechanism in Sec.~\ref{sec:routing} further refines this evidence using online optimization feedback.

\subsection{Adaptive Routing and Graph Composition}
\label{sec:routing}

The structured relation and task geometry defined in Sec.~\ref{sec:task_graph} estimate potential transfer, but cannot determine how a historical adapter affects optimization of the current task. GUST therefore augments them with online estimates of parameter interference and transfer utility.

\paragraph{Transfer-aware routing.}
At stage $k$, we quantify interference between the current adapter and historical adapter $\Delta\theta_j$ by averaging their directional conflict across adapted projections:
\begin{equation}
I_{kj}=\frac{1}{|\mathcal P|}\sum_{p\in\mathcal P}\left[-\operatorname{cos}_{F}\!\left(\Delta W_k^{(p)},\Delta W_j^{(p)}\right)\right]_+,
\label{eq:gust-interference}
\end{equation}
where $[x]_+=\max(x,0)$ and $\operatorname{cos}_{F}(A,B)=\langle A,B\rangle_F/(\|A\|_F\|B\|_F+\epsilon)$ is the stabilized cosine similarity under the Frobenius inner product, with $\epsilon>0$. A larger $I_{kj}$ indicates stronger conflict between update directions, and we set $I_{kk}=0$.

For each candidate source $j\leq k$, GUST combines the structured relation in Appendix~\ref{app:task-relations}, geometric compatibility, online utility $U_{kj}$, and interference in ~\eqref{eq:gust-interference} into
\begin{equation}
s_{kj}=\alpha_RR_{kj}+\alpha_SS_{kj}+\alpha_UU_{kj}-\alpha_II_{kj},
\label{eq:gust-scores}
\end{equation}
where $\alpha_R,\alpha_S,\alpha_U,\alpha_I\geq0$ are learned coefficients. The current adapter is included as a self-source with $R_{kk}=S_{kk}=1$. The routing weights are obtained by normalizing the scores in ~\eqref{eq:gust-scores}:
\begin{equation}
P_{kj}=\frac{\exp(s_{kj}/\tau)}{\sum_{m=1}^{k}\exp(s_{km}/\tau)},
\label{eq:gust-routing}
\end{equation}
where $\tau>0$ controls routing sharpness.

The utility $U_{kj}$ estimates whether increasing the contribution of adapter $j$ reduces the current prediction loss. It is initialized to zero and updated after each optimization step as
\begin{equation}
\widehat U_{kj}=-\frac{\partial\mathcal L_{\mathrm{task}}^{(k)}}{\partial P_{kj}},\qquad U_{kj}\leftarrow\gamma U_{kj}+(1-\gamma)\widehat U_{kj},
\label{eq:gust-utility}
\end{equation}
where $\gamma\in[0,1)$ is the smoothing coefficient. The updated utility is treated as a fixed statistic when computing ~\eqref{eq:gust-scores} at the next step. Positive utility promotes sources that improve the current objective, while the interference term suppresses conflicting updates.

\paragraph{Temporally ordered graph composition.}
After task $\mathcal T_i$ is acquired, its routing row $\{P_{ij}\}_{j=1}^{i}$ is frozen. Stacking the routing rows through stage $k$ gives a lower-triangular row-stochastic matrix $\mathbf P_k\in\mathbb R^{k\times k}$, with $P_{ij}=0$ for $j>i$. This temporal-order constraint prevents access to future tasks. To capture transfer through intermediate tasks, GUST propagates the routing weights as
$\mathbf Q_k=(1-\rho)\mathbf P_k+\rho\mathbf P_k^2$,
where $\rho\in[0,1]$ controls the contribution of two-hop paths. For each adapted projection $p$, the deployed update after stage $k$ is
\begin{equation}
\widetilde{\Delta W}_k^{(p)}=\sum_{j=1}^{k}Q_{kj}\Delta W_j^{(p)},
\label{eq:gust-composition}
\end{equation}
where $Q_{kj}$ is the $(k,j)$-th entry of $\mathbf Q_k$. The resulting model applies $W_0^{(p)}+\widetilde{\Delta W}_k^{(p)}$ at each adapted projection. 
At stage $k$, the composed update is used to evaluate each observed task $\mathcal T_t$ ($t\leq k$), using its corresponding prediction head $h_t$.
The contribution of each acquired adapter $\Delta\theta_t$ to the current composition is determined by the routing coefficient $Q_{kt}$.
The pretrained backbone remains frozen, and each task-specific adapter, key, routing row, and prediction head is fixed upon task acquisition.
As new tasks are acquired, the composed update evolves, potentially changing predictions for previously observed tasks. Retention is therefore evaluated by tracking prediction errors across stages.
Graph propagation determines the routing weights used to compose the stored adapters.

\paragraph{Continual optimization.}
At stage $k$, GUST optimizes the current adapter $\Delta\theta_k$, geometry residual $\mathbf d_k$, routing coefficients, and task-specific prediction head using only $\mathcal D_k$. The objective is
\begin{equation}
\mathcal L_k=\mathcal L_{\mathrm{task}}^{(k)}+\lambda_{\mathrm{geo}}\|\mathbf d_k\|_2^2,
\label{eq:gust-objective}
\end{equation}
where $\mathcal L_{\mathrm{task}}^{(k)}$ is the prediction loss on $\mathcal D_k$ and $\lambda_{\mathrm{geo}}\geq0$ limits deviation from the initial task descriptor in ~\eqref{eq:gust-geometry}. After optimization, the adapter, task key, and routing row are frozen and retained for subsequent stages. No historical examples are stored or replayed.

\begin{table*}[t]
\centering
\vspace{-0.2cm}
\caption{
\textbf{Final-stage performance in variable CL.}
Results are reported after learning all five variables.
Each metric is normalized by the corresponding Joint Training result,
and \emph{Avg.} denotes the macro average across variables.
\emph{Forget} denotes the average relative degradation of previously learned variables,
computed from the acquisition stage to the final stage according to Sec.~\ref{sec:experimental_setup}.
}
\label{tab:relative_final_stage}
\renewcommand{\arraystretch}{1.2}
\resizebox{\textwidth}{!}{
\begin{tabular}{l|cccccc|c|cccccc|c}
\toprule
& \multicolumn{6}{c|}{Relative wRMSE $\downarrow$}
& \multicolumn{1}{c|}{Forget}
& \multicolumn{6}{c|}{Relative ACC $\uparrow$}
& \multicolumn{1}{c}{Forget}
\\
\cmidrule(lr){2-7}
\cmidrule(lr){8-8}
\cmidrule(lr){9-14}
\cmidrule(l){15-15}

Method
& z500 & u10m & v10m & t850 & t2m & Avg.
& wRMSE
& z500 & u10m & v10m & t850 & t2m & Avg.
& ACC
\\
\midrule

Joint Training
& 1.00 & 1.00 & 1.00 & 1.00 & 1.00 & 1.00
& 0.00\%
& 1.00 & 1.00 & 1.00 & 1.00 & 1.00 & 1.00
& 0.00\%
\\

Finetuning
& 1.69 & 1.20 & 1.20 & 1.44 & 0.86 & 1.28
& 39.55\%
& 0.94 & 0.92 & 0.92 & 0.95 & 1.01 & 0.95
& 7.27\%
\\

EWC
& 1.65 & 1.18 & 1.18 & 1.41 & 0.87 & 1.26
& 37.07\%
& 0.95 & 0.92 & 0.93 & 0.95 & 1.01 & 0.95
& 6.71\%
\\

SimpleCIL
& 2.65 & 1.67 & 1.71 & 1.90 & 1.84 & 1.95
& \textbf{0.00\%}
& 0.79 & 0.55 & 0.46 & 0.82 & 0.86 & 0.70
& \textbf{0.00\%}
\\

L2P
& 2.89 & 1.53 & 1.44 & 1.54 & 1.69 & 1.82
& 10.74\%
& 0.85 & 0.74 & 0.77 & 0.91 & 0.89 & 0.83
& 3.04\%
\\

DualPrompt
& 2.78 & 1.48 & 1.46 & 1.58 & 1.44 & 1.75
& 10.90\%
& 0.86 & 0.74 & 0.75 & 0.91 & 0.94 & 0.84
& 2.68\%
\\

CODA-Prompt
& 2.59 & 1.43 & 1.40 & 1.57 & 1.48 & 1.69
& 29.80\%
& 0.88 & 0.79 & 0.80 & 0.94 & 0.94 & 0.87
& 4.64\%
\\

CPrompt
& 2.83 & 1.57 & 1.53 & 1.63 & 1.51 & 1.81
& 36.17\%
& 0.80 & 0.68 & 0.69 & 0.90 & 0.94 & 0.80
& 1.58\%
\\

Sd-LoRA
& 1.96 & 1.32 & 1.29 & 1.47 & 0.94 & 1.39
& 44.72\%
& 0.93 & 0.86 & 0.88 & 0.94 & 1.01 & 0.92
& 8.85\%
\\

InfLoRA
& 1.95 & 1.27 & 1.24 & 1.29 & 1.01 & 1.35
& 37.92\%
& 0.96 & 0.88 & 0.90 & 0.97 & 1.00 & 0.94
& 6.35\%
\\

GUST
& \textbf{1.30} & \textbf{1.10} & \textbf{1.09}
& \textbf{1.07} & \textbf{0.96} & \textbf{1.10}
& \textbf{9.67\%}
& \textbf{0.98} & \textbf{0.96} & \textbf{0.96}
& \textbf{1.00} & \textbf{1.00} & \textbf{0.98}
& \textbf{1.42\%}
\\

\bottomrule
\end{tabular}
}
\end{table*}

\section{Experiments}
\label{sec:experiments}

In this section, we first describe the experimental setup and then analyze the experimental results.

\subsection{Experimental Setup}
\label{sec:experimental_setup}

\paragraph{Benchmarks.}
Following the scenarios defined in Sec.~\ref{sec:problem}, we evaluate three CL benchmarks in which tasks arrive sequentially, only the current-task data are available, and performance is evaluated on all observed tasks without replay. The weather benchmarks use ERA5 data from WeatherBench~\citep{rasp2024weatherbench2}, with ClimaX~\citep{nguyen2023climax} as the pretrained backbone. Variable CL follows $Z_{500}\rightarrow U_{10}\rightarrow V_{10}\rightarrow T_{850}\rightarrow T_{2m}$, denoting 500-hPa geopotential height, 10-m zonal and meridional winds, 850-hPa temperature, and 2-m air temperature, respectively. Regional CL predicts the same variable set across $\mathrm{Europe}\rightarrow\mathrm{Australia}\rightarrow\text{North America}\rightarrow\text{South Asia}\rightarrow\text{South America}\rightarrow\text{East Asia}$. For variable CL, we use 1979--2015 for training, 2016 for validation, and 2017--2018 for testing. For regional CL, we use 1979--1998 for training, 1999 for validation, and 2000 for testing, with the same temporal split applied across all regions. Both weather benchmarks use a 72-hour (three-day) forecast lead time. Climate-projection CL uses ClimateBench~\citep{watsonparris2022climatebench}, with $\mathrm{CO_2}$, $\mathrm{SO_2}$, $\mathrm{CH_4}$, and black carbon as forcings and $\mathrm{tas}\rightarrow\mathrm{pr}\rightarrow\mathrm{pr90}\rightarrow\mathrm{diurnal}$ as response targets, corresponding to near-surface air temperature, precipitation, 90th-percentile precipitation, and diurnal temperature range.

\paragraph{Baselines.}
We compare GUST with sequential finetuning, independent task adapters, EWC~\citep{kirkpatrick2017ewc}, prompt-based methods (L2P, DualPrompt, and CODA-Prompt)~\citep{wang2022l2p,wang2022dualprompt,smith2023codaprompt}, and pretrained-model-based methods (SimpleCIL~\citep{zhou2025revisiting}, CPrompt~\citep{gao2024consistent}, InfLoRA~\citep{liang2024inflora}, and SD-LoRA~\citep{wu2025sd}).
Prompt-based methods insert learnable prompts into ClimaX's spatial token sequence before the Transformer encoder, with CPrompt additionally inserting prompts at an intermediate layer. L2P and DualPrompt retrieve prompts via cosine similarity to learned keys, with DualPrompt also using global prompts, while CODA-Prompt uses learned attention weights for prompt composition.
All methods use the same ClimaX forecasting regression head, replacing the original classification heads.
All methods follow the same task sequence without accessing historical raw data. Joint Training accesses all tasks simultaneously and serves as an offline oracle.
All methods use latitude-weighted MSE with method-specific auxiliary losses; adaptation details and learning rates are provided in Appendix~\ref{app:baseline-details}.

\paragraph{Evaluation metrics.}
For weather forecasting, we report latitude-weighted RMSE (wRMSE), anomaly correlation coefficient (ACC), and average forgetting on previously learned tasks. For a task $\mathcal T_i$ acquired at stage $i$, with prediction error $E_i^{(t)}$ after adaptation through stage $t$, we define its relative forgetting as $\Delta_{i\rightarrow t}=(E_i^{(t)}-E_i^{(i)})/E_i^{(i)}\times100\%$, where positive values indicate degradation and negative values indicate improvement. The reported forgetting is averaged over all previous tasks at the final adaptation stage. For regional CL, we compute the relative wRMSE change for each variable from its acquisition stage to the final stage, average over the five variables within each region, and then average over the five previously acquired regions. We additionally normalize each task's wRMSE and ACC by its Joint Training result and report their macro averages across tasks. For climate projection, we follow ClimateBench and report spatial NRMSE (NRMSE$_s$), global NRMSE (NRMSE$_g$), Total NRMSE, and RMSE, together with their oracle-normalized ratios averaged across response targets.  

\paragraph{Implementation details.}
All methods use the same backbone, data splits, AdamW optimizer, epoch budget, batch size, and evaluation protocol. Models are trained for 50 epochs per stage with batch size 24; learning rates are method-specific and are reported together with trainable parameter counts in Appendix~\ref{app:baseline-details}. GUST uses LoRA rank $r_{\mathrm L}=10$, routing temperature $\tau=1.0$, propagation coefficient $\rho=0.5$, utility smoothing coefficient $\gamma=0.95$, and geometry regularization coefficient $\lambda_{\mathrm{geo}}=0.1$. The variable-CL results in the main tables use seed 42; the mean and standard deviation over seeds 42, 3407, and 2026 are reported separately in Appendix~\ref{app:additional-analyses}.

\subsection{Experimental Results}
\label{sec:main_results}

\begin{figure*}[t]
    \centering
    \vspace{-0.2cm}
    \includegraphics[width=\linewidth]{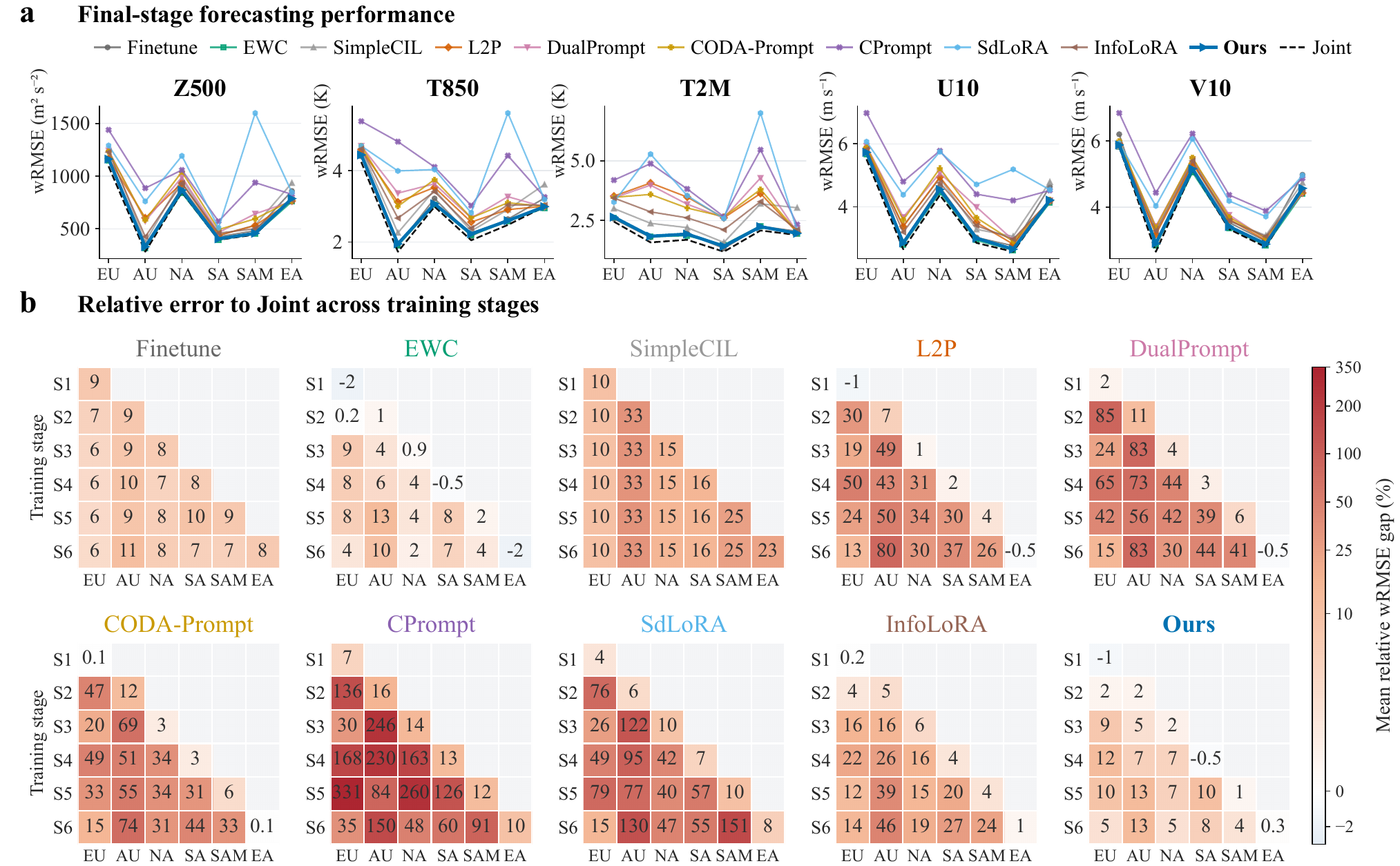}
    \vspace{-0.2cm}
\caption{
\textbf{Performance in regional CL.}
\textbf{(a)} Final-stage forecasting performance across six regions for five meteorological variables. $T_1$--$T_6$ follow the task order.
\textbf{(b)} Average relative wRMSE gap to Joint Training across variables at each adaptation stage and evaluation region. Each panel represents one method, and diagonal entries mark initial task acquisition. Positive and negative values indicate higher and lower error than Joint Training, respectively.
}
\vspace{-0.4cm}
    \label{fig:overall_results}
\end{figure*}

\paragraph{Variable CL.}
Table~\ref{tab:relative_final_stage} reports the final performance after sequentially learning $Z_{500}\rightarrow U_{10}\rightarrow V_{10}\rightarrow T_{850}\rightarrow T_{2m}$. Sequential finetuning achieves strong adaptation on the final $T_{2m}$ task, obtaining a relative wRMSE of $0.86$, but suffers from substantial degradation on previously learned variables, resulting in an average relative wRMSE of $1.28$ and an average relative ACC of $0.95$. GUST achieves the best overall balance between retention and adaptation, with an average relative wRMSE of $1.10$ and relative ACC of $0.98$, while remaining competitive on the newly learned $T_{2m}$ variable. Compared with the strongest baseline in average wRMSE, GUST reduces the relative wRMSE from $1.26$ to $1.10$ and improves average relative ACC from $0.95$ to $0.98$. Furthermore, GUST substantially alleviates forgetting: the relative wRMSE degradation of previously learned variables is reduced to $9.67\%$, compared with $37.07\%$ for EWC and $39.55\%$ for finetuning. The ACC forgetting is also limited to $1.42\%$, indicating that the proposed graph-guided update selection effectively preserves previously acquired variable representations while enabling CL.

\paragraph{Regional CL.}
Figure~\ref{fig:overall_results} shows that regional CL is comparatively less susceptible to forgetting, consistent with the empirical analysis in Sec.~\ref{sec:empirical_investigation}. Finetuning and EWC already remain relatively close to Joint Training, and GUST preserves this competitiveness while avoiding the large deviations exhibited by several prompt- and adapter-based baselines. Across the GUST heatmap in Fig.~\ref{fig:overall_results}(b), the average relative wRMSE gap remains between $-1\%$ and $13\%$ throughout adaptation; at the final stage, it averages approximately $5.9\%$ across the six regions. Measured from acquisition to the final stage across the five previously acquired regions, GUST has a mean relative wRMSE increase of $6.03\%$, compared with $-0.55\%$ for finetuning, $20.66\%$ for InfLoRA, and $66.92\%$ for SD-LoRA (Appendix~\ref{app:additional-analyses}). By comparison, CPrompt and SD-LoRA exceed a $100\%$ gap in several stage-task pairs. These results show that GUST remains robust when direct adaptation is already effective, without introducing substantial interference through unnecessary knowledge reuse.

\paragraph{Climate Projection CL.}
Table~\ref{tab:climate_final_forgetting} reports results after sequentially learning $\mathrm{tas}\rightarrow\mathrm{pr}\rightarrow\mathrm{pr90}\rightarrow\mathrm{diurnal}$. GUST achieves the lowest oracle-normalized error among continual-learning methods on all four metrics, with ratios of $2.23$ for NRMSE$_s$, $2.84$ for NRMSE$_g$, $2.68$ for Total NRMSE, and $1.62$ for RMSE. The next-best continual method, SimpleCIL, obtains corresponding ratios of $2.39$, $3.55$, $3.07$, and $1.84$. These results indicate that GUST maintains more consistent performance across heterogeneous climate-response targets instead of optimizing only a subset of objectives. Compared with sequential finetuning and regularization-based approaches such as EWC, GUST avoids the substantial performance degradation caused by sequential updates, especially under large changes in prediction objectives. The forgetting analysis further shows that GUST introduces moderate degradation on previous targets, with relative forgetting rates of $67.09\%$, $224.50\%$, $100.76\%$, and $53.92\%$ for NRMSE$_s$, NRMSE$_g$, Total, and RMSE, respectively. Although some baselines exhibit lower forgetting by limiting adaptation, their final-stage errors remain considerably higher, suggesting that GUST achieves a better balance between retaining previous climate-response knowledge and acquiring new predictive capabilities.

\paragraph{Ablation study.}
Table~\ref{tab:reported-final} reveals that historical adapter reuse is beneficial only when accompanied by mechanisms that control transfer. Naively enabling reuse increases the $Z_{500}$ wRMSE from $368.77$ to $510.84$ and decreases its ACC from $0.93$ to $0.88$, confirming that indiscriminate composition can introduce substantial interference. Adding task geometry partially recovers this degradation, reducing the $Z_{500}$ wRMSE to $396.40$, while transfer-aware routing further improves wRMSE across all five variables. Two-hop propagation provides another consistent gain over direct routing, reducing wRMSE from $328.79$, $2.46$, $2.50$, $1.80$, and $1.71$ to $315.64$, $2.41$, $2.44$, $1.75$, and $1.55$, respectively. Comparing the full model with its no-geometry variant further shows that task geometry primarily benefits the earliest variables, especially $Z_{500}$, although small trade-offs remain on some later variables. Overall, the results identify adaptive routing and graph propagation as the main mechanisms that convert stored adapters into useful transferable knowledge.

\begin{table*}[t]
\centering
\caption{\textbf{Final-stage performance and forgetting in climate projection CL.} Results are reported after learning all four response targets. \emph{Value} denotes the mean final-stage metric ratio relative to joint training across all four targets, while \emph{Forget} denotes the average relative degradation of the three previously learned targets, following the forgetting definition in Appendix~\ref{app:climate-detailed}. Lower values indicate better performance. The best and second-best continual results are marked in bold and underlined, respectively, joint training is excluded from ranking.}
\label{tab:climate_final_forgetting}
\renewcommand{\arraystretch}{1.15}
\resizebox{0.9\textwidth}{!}{
\begin{tabular}{l|cc|cc|cc|cc}
\toprule
& \multicolumn{2}{c|}{NRMSEs $\downarrow$}
& \multicolumn{2}{c|}{NRMSEg $\downarrow$}
& \multicolumn{2}{c|}{Total $\downarrow$}
& \multicolumn{2}{c}{RMSE $\downarrow$} \\
\cmidrule(lr){2-3}
\cmidrule(lr){4-5}
\cmidrule(lr){6-7}
\cmidrule(l){8-9}
Method
& Value & Forget (\%)
& Value & Forget (\%)
& Value & Forget (\%)
& Value & Forget (\%) \\
\midrule
Joint Training
& 1.00 & --
& 1.00 & --
& 1.00 & --
& 1.00 & -- \\
\midrule
Finetuning
& 3.54 & 259.16
& 5.99 & 550.35
& 4.88 & 339.92
& 2.52 & 159.71 \\

EWC
& 3.54 & 392.98
& 6.18 & 1145.86
& 4.95 & 713.68
& 2.52 & 213.69 \\

L2P
& 3.58 & 118.61
& 5.24 & 158.91
& 4.71 & 162.39
& 2.54 & 97.42 \\

DualPrompt
& 3.52 & 51.03
& 6.02 & 50.81
& 4.86 & 53.18
& 2.49 & 39.68 \\

CODA-Prompt
& 3.44 & 240.31
& 5.02 & 260.33
& 4.54 & 239.26
& 2.47 & 147.75 \\

SimpleCIL
& \underline{2.39}
& \textcolor{black}{\textbf{0.00}}
& \underline{3.55}
& \underline{0.00}
& \underline{3.07}
& \textcolor{black}{\textbf{0.00}}
& \underline{1.84}
& \textcolor{black}{\textbf{0.00}} \\

CPrompt
& 2.97
& \underline{25.66}
& 4.73
& \textcolor{black}{\textbf{-13.89}}
& 3.72
& \underline{1.36}
& 2.14
& \underline{18.67} \\

SD-LoRA
& 3.72 & 366.03
& 7.04 & 744.77
& 5.34 & 563.66
& 2.60 & 211.25 \\

InfLoRA
& 3.74 & 40.50
& 5.49 & 146.07
& 4.82 & 60.39
& 2.64 & 24.69 \\

GUST
& \textcolor{black}{\textbf{2.23}} & 67.09
& \textcolor{black}{\textbf{2.84}} & 224.50
& \textcolor{black}{\textbf{2.68}} & 100.76
& \textcolor{black}{\textbf{1.62}} & 53.92 \\
\bottomrule
\end{tabular}}
\end{table*}

\begin{table*}[t]
\centering
\caption{\textbf{Ablation study in variable CL.} Performance is reported after learning all five variables. Lower wRMSE and higher ACC are better.}
\label{tab:reported-final}
\small
\setlength{\tabcolsep}{1.4pt}
\renewcommand{\arraystretch}{1.15}
\resizebox{0.85\textwidth}{!}{
\begin{tabular*}{\linewidth}{@{\extracolsep{\fill}}ccccrrrrrrrrrr@{}}
\toprule
\multicolumn{4}{c}{Mechanisms} &
\multicolumn{2}{c}{z500} &
\multicolumn{2}{c}{u10m} &
\multicolumn{2}{c}{v10m} &
\multicolumn{2}{c}{t850} &
\multicolumn{2}{c}{t2m}
\\
\cmidrule(lr){1-4}
\cmidrule(lr){5-6}
\cmidrule(lr){7-8}
\cmidrule(lr){9-10}
\cmidrule(lr){11-12}
\cmidrule(lr){13-14}
Reuse &
Geometry &
Routing &
2-hop &
wRMSE & ACC &
wRMSE & ACC &
wRMSE & ACC &
wRMSE & ACC &
wRMSE & ACC
\\
\midrule
$\times$ & $\times$ & $\times$ & $\times$ 
& 368.77 & 0.93
& 2.50 & \textbf{0.83}
& 2.59 & \textbf{0.83}
& 1.87 & \textbf{0.94}
& 1.64 & 0.94
\\

\checkmark & $\times$ & $\times$ & $\times$
& 510.84 & 0.88
& 2.86 & 0.74
& 2.82 & 0.75
& 2.33 & 0.89
& 1.53 & \textbf{0.96}
\\

\checkmark & \checkmark & $\times$ & $\times$
& 396.40 & 0.92
& 2.60 & 0.78
& 2.67 & 0.77
& 1.91 & 0.92
& 1.95 & 0.93
\\

\checkmark & \checkmark & \checkmark & $\times$
& 328.79 & \textbf{0.95}
& 2.46 & 0.81
& 2.50 & 0.80
& 1.80 & 0.93
& 1.71 & 0.95
\\

\checkmark & $\times$ & \checkmark & \checkmark
& 334.11 & \textbf{0.95}
& 2.43 & 0.81
& \textbf{2.43} & 0.81
& \textbf{1.66} & \textbf{0.94}
& \textbf{1.46} & \textbf{0.96}
\\

\checkmark & \checkmark & \checkmark & \checkmark
& \textbf{315.64} & \textbf{0.95}
& \textbf{2.41} & 0.82
& 2.44 & 0.81
& 1.75 & \textbf{0.94}
& 1.55 & 0.95
\\
\bottomrule
\end{tabular*}
}
\end{table*}

\paragraph{Graph-term ablations and a learned simplex router.}
Removing each routing term ($R$, $U$, or $I$) increases wRMSE across all five variables. Specifically, removing $R$ raises wRMSE by $20.1\%$ on $Z_{500}$ and $20.6\%$ on $T_{850}$, removing $U$ increases $T_{2m}$ wRMSE by $14.2\%$, and removing $I$ causes increases of $0.6\%$--$2.0\%$.
Compared with a parameter-matched learned simplex adapter mixture ($1.644$M versus $1.638$M), GUST achieves lower wRMSE on four of five variables, while the simplex mixture performs slightly better on $T_{2m}$ (wRMSE: $1.51$ versus $1.55$; ACC: $0.96$ versus $0.95$). Further results are in Appendix~\ref{app:additional-analyses}.

\paragraph{Task-order robustness and seed variability.}
Across three task orders (original, reversed, and shuffled), GUST maintains relative wRMSE of $1.0931$--$1.1206$ and relative ACC of $0.9803$--$0.9824$, with maximum wRMSE and ACC forgetting of $14.26\%$ and $1.65\%$, respectively.
Across three seeds (42, 3407, and 2026), GUST achieves relative wRMSE of $1.10\pm0.01$, relative ACC of $0.98\pm0.00$, wRMSE forgetting of $8.79\pm1.11\%$, and ACC forgetting of $1.52\pm0.17\%$. Comparisons with other methods are provided in Appendix~\ref{app:additional-analyses}.

\paragraph{Directional transfer analysis.}
Path-removal experiments across all 20 directed task pairs reveal asymmetric transfer contributions.
For $T_{2m}$, removing paths from $Z_{500}$, $U_{10}$, $V_{10}$, and $T_{850}$ increases wRMSE by $12.15\%$, $14.60\%$, $9.49\%$, and $7.48\%$, respectively, with all corresponding approximate simultaneous $95\%$ cluster-bootstrap confidence intervals above zero. The $U_{10}\rightarrow T_{2m}$ contribution exceeds its reverse by $13.98$ percentage points.
Two-hop routing masses are non-uniform and target-dependent, with $U_{10}\rightarrow V_{10}$ receiving the largest scaled mass for targets $Z_{500}$, $T_{850}$, and $T_{2m}$. Further results are provided in Appendix~\ref{app:additional-analyses}.

\paragraph{Computational cost.}
With five tasks, GUST uses $0.530$M trainable parameters per task and stores $109.732$M parameters in total, compared with $108.089$M for full fine-tuning.
GUST requires $8.54$ hours per training stage and $90.16$ ms inference latency at batch size one, with the additional cost arising from graph routing and adapter composition (Table~\ref{tab:efficiency}).

\begin{table*}[t]
\centering
\caption{\textbf{Computational cost in variable CL} ($K=5$), measured on one NVIDIA GeForce RTX 5090 with batch size 1.}
\label{tab:efficiency}
\small
\renewcommand{\arraystretch}{1.1}
\resizebox{\textwidth}{!}{
\begin{tabular}{lrrrr}
\toprule
Method & Trainable parameters per task (M) & Stored parameters after $K$ tasks (M) & Training time per stage (h) & Inference latency (ms) \\
\midrule
Finetuning & 108.089 & 108.089 & 7.34 & 7.64 \\
L2P & 2.450 & 108.242 & 4.95 & 9.82 \\
InfLoRA & 0.328 & 109.399 & 4.70 & 9.08 \\
GUST & 0.530 & 109.732 & 8.54 & 90.16 \\
\bottomrule
\end{tabular}}
\end{table*}

\section{Conclusion}
\label{sec:conclusion}

In this work, we studied continual learning for weather and climate foundation models across evolving atmospheric variables, geographical regions, and climate-response targets. Our empirical investigation shows that forgetting is governed by how the task evolves. Direct sequential adaptation can remain competitive under compatible task shifts, but changes in prediction targets can severely disrupt acquired capabilities. Moreover, retention alone is insufficient because cross-task transfer is uneven and directional. To address these challenges, we introduced a parameter-efficient and replay-free method that preserves task-specific updates in frozen low-rank adapters and selectively composes them through a temporally ordered task graph. Across all three settings, our method achieves the strongest overall balance between acquiring new capabilities and retaining previous ones, while revealing structured patterns of knowledge transfer. More broadly, our results suggest that weather and climate foundation models should be viewed as evolving systems instead of static checkpoints. Future work can extend CL to changing temporal regimes, resolutions, forecast horizons, and observing systems, while scaling to longer task sequences through adapter consolidation and bounded memory growth. Incorporating stronger physical and mechanistic knowledge into transfer modeling may further improve robustness and interpretability. These directions could enable Earth-system foundation models to accumulate knowledge reliably throughout long-term deployment.

\section*{Acknowledgements}
This work is supported by National Natural Science Foundation of China (No. U25A20437), Major Fundamental Research Project of Hunan Province under Grant (No. 2025JC0005), the Postdoctoral Fellowship Program, China Postdoctoral Science Foundation (No. BX20250488) and Beijing Nova Program under Grant (No. 202604841279).
\nocite{langley00}

\bibliography{example_paper}
\bibliographystyle{icml2027}

\newpage
\appendix
\onecolumn
\section{Task Relation and Descriptor Construction}
\label{app:task-relations}

GUST uses the same memory, routing, and composition mechanisms across all three CL scenarios. The scenario-specific components are the relation prior $R_{ij}$ and the fixed descriptor $e(\mathcal T_i)$ used to initialize the task key in Eq.~\ref{eq:gust-geometry}. For a source task $\mathcal T_j$ and recipient task $\mathcal T_i$, $R_{ij}\in[0,1]$ measures their prior relevance before online transfer feedback is observed. All task statistics are computed when the corresponding task is encountered and retained only as lightweight metadata, without storing historical examples.

For two descriptor vectors $\mathbf a$ and $\mathbf b$, we define
\begin{equation}
\operatorname{sim}(\mathbf a,\mathbf b)=\frac{1}{2}\left(1+\frac{\mathbf a^\top\mathbf b}{\|\mathbf a\|_2\|\mathbf b\|_2+\epsilon}\right),
\label{eq:app-similarity}
\end{equation}
where $\epsilon>0$ ensures numerical stability. Continuous descriptor components are rescaled using fixed, task-independent normalization before computing this similarity.

\paragraph{Variable CL.}
For $\mathcal T_i=\mathcal T^{\mathrm{WF}}(\{v_i\},\Omega)$, the relation prior combines physical coupling with statistical association. The physical relation from source variable $v_j$ to target variable $v_i$ is
\begin{equation}
R_{ij}^{\mathrm{phys}}=c_{\mathrm{type}}(v_j,v_i)c_{\mathrm{level}}(v_j,v_i),
\label{eq:app-physical-relation}
\end{equation}
where $c_{\mathrm{type}}\in[0,1]$ is a fixed directed relation between variable categories and $c_{\mathrm{level}}\in[0,1]$ reflects compatibility between their vertical levels. This term serves as a coarse physical prior without explicitly modeling atmospheric dynamics. We complement it with an input-to-target association computed from the current dataset:
\begin{equation}
R_{ij}^{\mathrm{stat}}=\left|\operatorname{Corr}_{\mathcal D_i}\!\left(\langle\mathcal X_{v_j}\rangle_{\Omega},\langle\mathcal Y_{v_i}\rangle_{\Omega}\right)\right|,
\label{eq:app-statistical-relation}
\end{equation}
where $\langle\cdot\rangle_{\Omega}$ denotes spatial averaging. The resulting prior is
\begin{equation}
R_{ij}=\lambda_{\mathrm{phys}}R_{ij}^{\mathrm{phys}}+(1-\lambda_{\mathrm{phys}})R_{ij}^{\mathrm{stat}},
\label{eq:app-variable-relation}
\end{equation}
where $\lambda_{\mathrm{phys}}\in[0,1]$. If $v_j$ is unavailable as an input channel for $\mathcal T_i$, only the physical relation is used. The fixed task descriptor $e(\mathcal T_i)$ is the frozen pretrained embedding of variable $v_i$.

\paragraph{Regional CL.}
For $\mathcal T_i=\mathcal T^{\mathrm{WF}}(\mathcal V,\Omega_i)$, each region is represented by a geographical descriptor $\mathbf g_i$ and a climatological descriptor $\mathbf c_i$. The former encodes the center and spatial extent of $\Omega_i$, while the latter contains the means and standard deviations of the variables in $\mathcal V$ computed from $\mathcal D_i$. We define
\begin{equation}
R_{ij}=\lambda_{\mathrm{geo}}\operatorname{sim}(\mathbf g_i,\mathbf g_j)+(1-\lambda_{\mathrm{geo}})\operatorname{sim}(\mathbf c_i,\mathbf c_j),
\label{eq:app-regional-relation}
\end{equation}
where $\lambda_{\mathrm{geo}}\in[0,1]$ balances geographical and climatological similarity. The fixed task descriptor is their concatenation, $e(\mathcal T_i)=[\mathbf g_i;\mathbf c_i]$.

\paragraph{Climate-projection CL.}
For $\mathcal T_i=\mathcal T^{\mathrm{CP}}(r_i,\Omega)$, tasks share the same forcing channels but differ in their climate-response targets. We characterize each target by a forcing-response signature
\begin{equation}
\mathbf a_i=\left[\operatorname{Corr}_{\mathcal D_i}\!\left(\langle\mathcal X_c\rangle_{\Omega},\langle\mathcal Y_{r_i}\rangle_{\Omega}\right)\right]_{c\in\mathcal C},
\label{eq:app-forcing-signature}
\end{equation}
where $\mathcal C$ denotes the fixed set of forcing channels. The relation prior and task descriptor are
\begin{equation}
R_{ij}=\operatorname{sim}(\mathbf a_i,\mathbf a_j),\qquad e(\mathcal T_i)=[\mathbf e_{r_i};\mathbf a_i],
\label{eq:app-climate-relation}
\end{equation}
where $\mathbf e_{r_i}$ is a fixed identity embedding of response target $r_i$. The forcing-response signature captures similarity in how different targets respond to the shared forcing trajectories.

For all scenarios, we set $R_{ii}=1$ and $R_{ij}=0$ for $j>i$. Although the regional and climate similarities can be symmetric, they are instantiated only on temporally admissible edges $j\rightarrow i$. Online utility and interference subsequently make the learned routing directional. Once $\mathcal T_i$ is acquired, its relation metadata and descriptor are frozen together with its adapter. The residual $\mathbf d_i$, task key $\mathbf z_i$, routing weights, and graph propagation follow Secs.~\ref{sec:task_graph} and~\ref{sec:routing}.


\section{Continual Optimization Algorithm}
\label{app:algorithm}

Algorithm~\ref{alg:gust} summarizes the continual adaptation procedure.

\begin{algorithm}[t]
\caption{Graph-Guided Continual Adaptation}
\label{alg:gust}
\begin{algorithmic}[1]

\REQUIRE
Pretrained backbone $f_{\theta_0}$,
task stream $\{\mathcal T_1,\ldots,\mathcal T_N\}$

\FOR{$t=1,\ldots,N$}

\STATE Initialize new adapter $\Delta W_t$

\STATE Construct task node
$(\mathcal T_t,k_t,\Delta W_t)$

\STATE Update task relation graph $R$

\STATE Compute routing scores $s_{ij}$

\STATE Obtain routing matrix $M$

\STATE Optimize current adapter,
geometry residual and routing parameters,
and task-specific prediction head

\STATE Freeze $\Delta W_t$, task key, routing row,
and prediction head

\ENDFOR

\end{algorithmic}
\end{algorithm}

\section{Detailed Results for Variable Continual Learning}
\label{app:variable-detailed}
\begin{figure}[!ht]
\centering
\includegraphics[width=\linewidth]{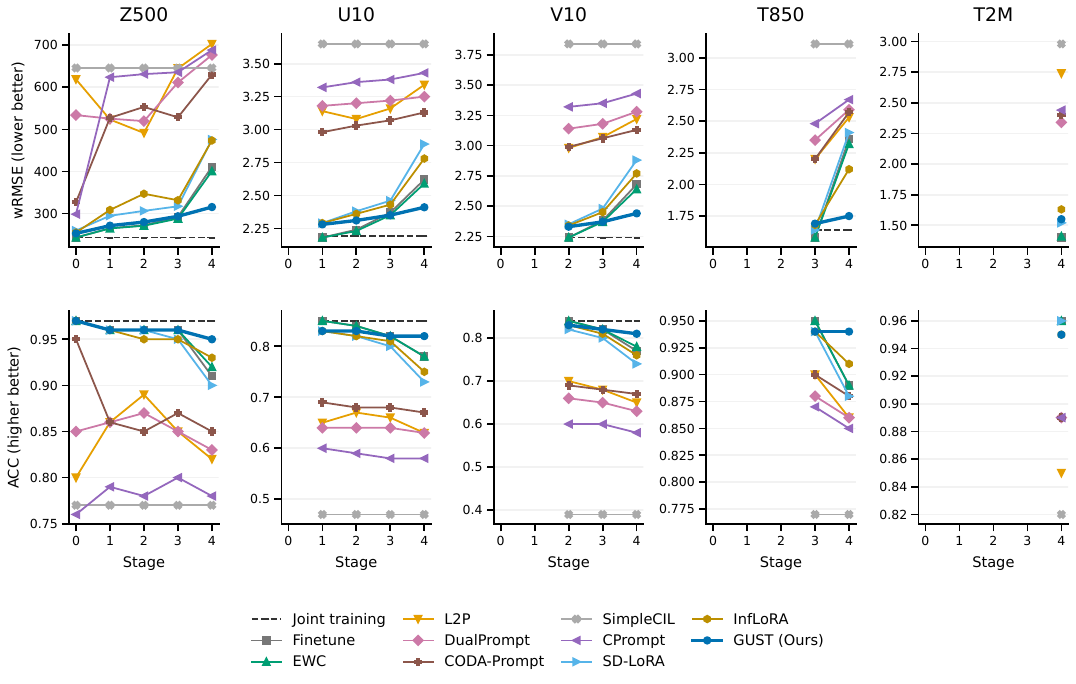}
\caption{Variable-wise performance across the five learning stages. Top: wRMSE (lower is better); bottom: ACC (higher is better). Each column uses its own vertical scale. Curves begin at acquisition; T2M has only one observed stage. Dashed joint-training references are shown only over observed stages.}
\label{fig:variable-trajectories}
\end{figure}

Stages $S_0$--$S_4$ successively introduce Z500, U10, V10, T850, and T2M. Figure~\ref{fig:variable-trajectories} reports each variable from its acquisition stage onward. The five tables give all supplied absolute wRMSE and ACC scores, preserving two decimal places. The constant joint-training scores are offline references, not a sequential training trajectory. ``Ours'' is labeled GUST throughout.

\paragraph{Performance across stages.}
GUST's advantage on older variables is most evident after the final update: its final wRMSE is lower than all other reported continual methods on Z500, U10, V10, and T850. Finetuning and EWC achieve lower wRMSE on the newly introduced T2M. These results exhibit a trade-off between retention and new-task prediction. Since initial scores differ across methods, absolute trajectories should not be interpreted as a comparison of forgetting alone. ACC ties are based on the supplied two-decimal precision; repeated-run uncertainty is not available in these results.

\clearpage
\begin{table}[!ht]
\centering
\caption{Z500 performance after each observed stage. Bold marks the best continual result, including ties at the supplied precision; joint training is a separate reference.}
\label{tab:variable-stages-z500}
\small
\setlength{\tabcolsep}{3pt}
\begin{tabular}{lrrrrrrrrrr}
\toprule
 & \multicolumn{5}{c}{wRMSE $\downarrow$} & \multicolumn{5}{c}{ACC $\uparrow$} \\
\cmidrule(lr){2-6}\cmidrule(lr){7-11}
Method & $S_0$ & $S_1$ & $S_2$ & $S_3$ & $S_4$ & $S_0$ & $S_1$ & $S_2$ & $S_3$ & $S_4$ \\
\midrule
Joint training & 243.19 & 243.19 & 243.19 & 243.19 & 243.19 & 0.97 & 0.97 & 0.97 & 0.97 & 0.97 \\
\midrule
Finetune & 243.38 & 265.34 & 272.33 & 292.24 & 411.31 & \textbf{0.97} & \textbf{0.96} & \textbf{0.96} & \textbf{0.96} & 0.91 \\
EWC & \textbf{243.34} & \textbf{264.95} & \textbf{271.22} & \textbf{288.25} & 400.96 & \textbf{0.97} & \textbf{0.96} & \textbf{0.96} & \textbf{0.96} & 0.92 \\
L2P & 618.78 & 523.30 & 491.41 & 644.59 & 702.66 & 0.80 & 0.86 & 0.89 & 0.85 & 0.82 \\
DualPrompt & 533.78 & 525.37 & 519.54 & 611.14 & 676.39 & 0.85 & 0.86 & 0.87 & 0.85 & 0.83 \\
CODA-Prompt & 327.00 & 527.32 & 553.22 & 528.52 & 629.97 & 0.95 & 0.86 & 0.85 & 0.87 & 0.85 \\
SimpleCIL & 645.57 & 645.57 & 645.57 & 645.57 & 645.57 & 0.77 & 0.77 & 0.77 & 0.77 & 0.77 \\
CPrompt & 298.66 & 623.70 & 631.03 & 635.48 & 688.13 & 0.76 & 0.79 & 0.78 & 0.80 & 0.78 \\
SD-LoRA & 259.83 & 294.90 & 306.52 & 317.41 & 475.99 & \textbf{0.97} & \textbf{0.96} & \textbf{0.96} & 0.95 & 0.90 \\
InfLoRA & 255.05 & 308.66 & 347.14 & 331.72 & 473.63 & \textbf{0.97} & \textbf{0.96} & 0.95 & 0.95 & 0.93 \\
\midrule
GUST (Ours) & 253.11 & 271.49 & 280.00 & 293.72 & \textbf{315.64} & \textbf{0.97} & \textbf{0.96} & \textbf{0.96} & \textbf{0.96} & \textbf{0.95} \\
\bottomrule
\end{tabular}
\end{table}

\begin{table}[!ht]
\centering
\caption{U10 performance after each observed stage. Bold marks the best continual result, including ties at the supplied precision; joint training is a separate reference.}
\label{tab:variable-stages-u10}
\small
\setlength{\tabcolsep}{3pt}
\begin{tabular}{lrrrrrrrr}
\toprule
 & \multicolumn{4}{c}{wRMSE $\downarrow$} & \multicolumn{4}{c}{ACC $\uparrow$} \\
\cmidrule(lr){2-5}\cmidrule(lr){6-9}
Method & $S_1$ & $S_2$ & $S_3$ & $S_4$ & $S_1$ & $S_2$ & $S_3$ & $S_4$ \\
\midrule
Joint training & 2.19 & 2.19 & 2.19 & 2.19 & 0.85 & 0.85 & 0.85 & 0.85 \\
\midrule
Finetune & \textbf{2.18} & 2.24 & 2.37 & 2.62 & \textbf{0.85} & \textbf{0.84} & \textbf{0.82} & 0.78 \\
EWC & \textbf{2.18} & \textbf{2.23} & \textbf{2.35} & 2.59 & \textbf{0.85} & \textbf{0.84} & \textbf{0.82} & 0.78 \\
L2P & 3.14 & 3.08 & 3.16 & 3.34 & 0.65 & 0.67 & 0.66 & 0.63 \\
DualPrompt & 3.18 & 3.20 & 3.22 & 3.25 & 0.64 & 0.64 & 0.64 & 0.63 \\
CODA-Prompt & 2.98 & 3.03 & 3.07 & 3.13 & 0.69 & 0.68 & 0.68 & 0.67 \\
SimpleCIL & 3.65 & 3.65 & 3.65 & 3.65 & 0.47 & 0.47 & 0.47 & 0.47 \\
CPrompt & 3.32 & 3.36 & 3.38 & 3.43 & 0.60 & 0.59 & 0.58 & 0.58 \\
SD-LoRA & 2.29 & 2.38 & 2.46 & 2.89 & 0.83 & 0.82 & 0.80 & 0.73 \\
InfLoRA & 2.29 & 2.36 & 2.43 & 2.78 & 0.83 & 0.82 & 0.81 & 0.75 \\
\midrule
GUST (Ours) & 2.28 & 2.31 & \textbf{2.35} & \textbf{2.41} & 0.83 & 0.83 & \textbf{0.82} & \textbf{0.82} \\
\bottomrule
\end{tabular}
\end{table}

\clearpage
\begin{table}[!ht]
\centering
\caption{V10 performance after each observed stage. Bold marks the best continual result, including ties at the supplied precision; joint training is a separate reference.}
\label{tab:variable-stages-v10}
\small
\setlength{\tabcolsep}{3pt}
\begin{tabular}{lrrrrrr}
\toprule
 & \multicolumn{3}{c}{wRMSE $\downarrow$} & \multicolumn{3}{c}{ACC $\uparrow$} \\
\cmidrule(lr){2-4}\cmidrule(lr){5-7}
Method & $S_2$ & $S_3$ & $S_4$ & $S_2$ & $S_3$ & $S_4$ \\
\midrule
Joint training & 2.24 & 2.24 & 2.24 & 0.84 & 0.84 & 0.84 \\
\midrule
Finetune & \textbf{2.24} & 2.38 & 2.68 & \textbf{0.84} & \textbf{0.82} & 0.77 \\
EWC & \textbf{2.24} & \textbf{2.37} & 2.64 & \textbf{0.84} & \textbf{0.82} & 0.78 \\
L2P & 2.98 & 3.07 & 3.22 & 0.70 & 0.68 & 0.65 \\
DualPrompt & 3.14 & 3.18 & 3.28 & 0.66 & 0.65 & 0.63 \\
CODA-Prompt & 2.99 & 3.06 & 3.13 & 0.69 & 0.68 & 0.67 \\
SimpleCIL & 3.84 & 3.84 & 3.84 & 0.39 & 0.39 & 0.39 \\
CPrompt & 3.32 & 3.35 & 3.43 & 0.60 & 0.60 & 0.58 \\
SD-LoRA & 2.35 & 2.48 & 2.88 & 0.82 & 0.80 & 0.74 \\
InfLoRA & 2.34 & 2.45 & 2.77 & 0.83 & 0.81 & 0.76 \\
\midrule
GUST (Ours) & 2.33 & \textbf{2.37} & \textbf{2.44} & 0.83 & \textbf{0.82} & \textbf{0.81} \\
\bottomrule
\end{tabular}
\end{table}

\begin{table}[!ht]
\centering
\caption{T850 performance after each observed stage. Bold marks the best continual result, including ties at the supplied precision; joint training is a separate reference.}
\label{tab:variable-stages-t850}
\small
\setlength{\tabcolsep}{3pt}
\begin{tabular}{lrrrr}
\toprule
 & \multicolumn{2}{c}{wRMSE $\downarrow$} & \multicolumn{2}{c}{ACC $\uparrow$} \\
\cmidrule(lr){2-3}\cmidrule(lr){4-5}
Method & $S_3$ & $S_4$ & $S_3$ & $S_4$ \\
\midrule
Joint training & 1.64 & 1.64 & 0.94 & 0.94 \\
\midrule
Finetune & \textbf{1.58} & 2.36 & \textbf{0.95} & 0.89 \\
EWC & \textbf{1.58} & 2.32 & \textbf{0.95} & 0.89 \\
L2P & 2.20 & 2.53 & 0.90 & 0.86 \\
DualPrompt & 2.35 & 2.59 & 0.88 & 0.86 \\
CODA-Prompt & 2.20 & 2.57 & 0.90 & 0.88 \\
SimpleCIL & 3.11 & 3.11 & 0.77 & 0.77 \\
CPrompt & 2.48 & 2.67 & 0.87 & 0.85 \\
SD-LoRA & 1.64 & 2.41 & 0.94 & 0.88 \\
InfLoRA & 1.68 & 2.12 & 0.94 & 0.91 \\
\midrule
GUST (Ours) & 1.69 & \textbf{1.75} & 0.94 & \textbf{0.94} \\
\bottomrule
\end{tabular}
\end{table}

\begin{table}[!ht]
\centering
\caption{T2M performance after each observed stage. Bold marks the best continual result, including ties at the supplied precision; joint training is a separate reference.}
\label{tab:variable-stages-t2m}
\small
\setlength{\tabcolsep}{3pt}
\begin{tabular}{lrr}
\toprule
 & \multicolumn{1}{c}{wRMSE $\downarrow$} & \multicolumn{1}{c}{ACC $\uparrow$} \\
\cmidrule(lr){2-2}\cmidrule(lr){3-3}
Method & $S_4$ & $S_4$ \\
\midrule
Joint training & 1.62 & 0.95 \\
\midrule
Finetune & \textbf{1.40} & \textbf{0.96} \\
EWC & 1.41 & \textbf{0.96} \\
L2P & 2.74 & 0.85 \\
DualPrompt & 2.34 & 0.89 \\
CODA-Prompt & 2.40 & 0.89 \\
SimpleCIL & 2.98 & 0.82 \\
CPrompt & 2.44 & 0.89 \\
SD-LoRA & 1.52 & \textbf{0.96} \\
InfLoRA & 1.63 & 0.95 \\
\midrule
GUST (Ours) & 1.55 & 0.95 \\
\bottomrule
\end{tabular}
\end{table}

\section{Detailed Results for Regional Continual Learning}
\label{app:regional-detailed}
The regional sequence in this experiment is Europe (EU), Australia (AU), North America (NA), South Asia (SA), South America (SAM), and East Asia (EA), corresponding to stages 1--6. All five variables are evaluated at a three-day forecast horizon. GUST is denoted by ``Ours'' in the source results. Scores are reported to the supplied precision of two decimal places.

\paragraph{Retention since acquisition.}
We compare each region with its own score immediately after acquisition. For method $m$, variable $v$, region $r$ acquired at stage $a_r$, and evaluation stage $s\geq a_r$, we report
\begin{align}
\Delta^{\mathrm{RMSE}}_{m,s,r}&=\frac{100}{5}\sum_v\left(\frac{e_{m,s,r,v}}{e_{m,a_r,r,v}}-1\right),\\
\Delta^{\mathrm{ACC}}_{m,s,r}&=\frac{100}{5}\sum_v\left(c_{m,a_r,r,v}-c_{m,s,r,v}\right).
\end{align}
Here $e$ and $c$ denote wRMSE and ACC. Positive values indicate deterioration; negative values indicate improvement. The wRMSE change is computed per variable before averaging, so quantities with different physical scales are not averaged directly. ACC changes are absolute differences expressed in percentage points, avoiding division by small or negative ACC values. These quantities describe retention relative to acquisition, not gaps to joint training or losses from the best historical score. Initial performance differs across methods; small changes alone do not establish strong prediction performance.

\begin{figure}[!ht]
\centering
\includegraphics[width=\linewidth]{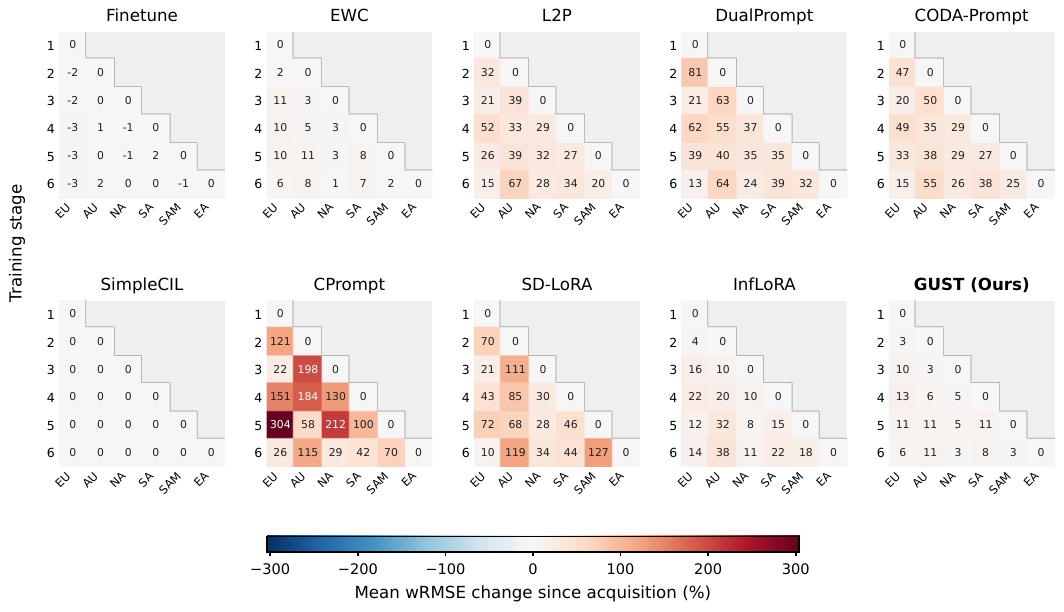}
\caption{Regional wRMSE changes since acquisition, averaged over the five variables. Rows are training stages; columns are regions in acquisition order. All ten continual methods share one color scale. Gray cells denote regions not yet observed. Diagonal zeros follow from the definition; annotations are rounded to whole percentages.}
\label{fig:regional-retention-rmse}
\end{figure}
\begin{figure}[!ht]
\centering
\includegraphics[width=\linewidth]{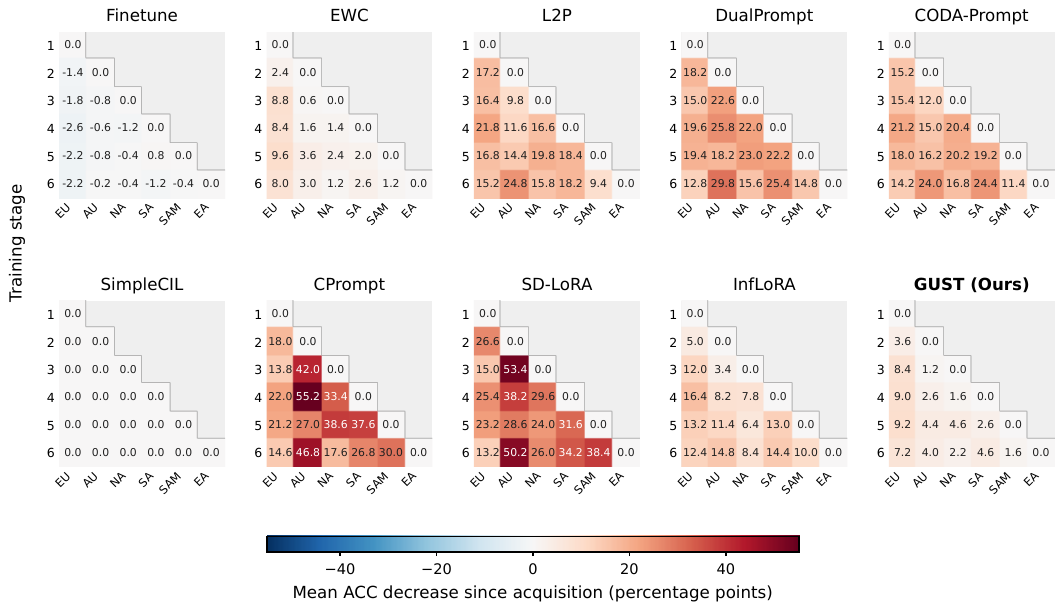}
\caption{Mean regional ACC decrease since acquisition in percentage points. Positive values indicate lower ACC than at acquisition. All methods share one color scale; annotations use one decimal place. Gray cells indicate unseen regions.}
\label{fig:regional-retention-acc}
\end{figure}

\clearpage
\paragraph{ACC retention and absolute scores.}
Figure~\ref{fig:regional-retention-acc} provides the corresponding ACC changes. Table~\ref{tab:regional-joint} lists the offline reference. The following method-specific tables report every available absolute score at every stage, including the acquisition stage; future-region scores are omitted rather than treated as zero. The source does not provide repeated-run uncertainty estimates.
\begin{table}[!ht]
\caption{Offline joint-training reference for the regional experiment (three-day forecast horizon).}
\label{tab:regional-joint}
\centering
\footnotesize
\setlength{\tabcolsep}{4pt}
\renewcommand{\arraystretch}{1.02}
\begin{tabular}{lrrrrrrrrrr}
\toprule
 & \multicolumn{5}{c}{wRMSE $\downarrow$} & \multicolumn{5}{c}{ACC $\uparrow$} \\
\cmidrule(lr){2-6}\cmidrule(lr){7-11}
Region & Z500 & U10 & V10 & T850 & T2M & Z500 & U10 & V10 & T850 & T2M \\
\midrule
EU & 1092.49 & 5.51 & 5.82 & 4.24 & 2.45 & 0.33 & 0.30 & 0.13 & 0.28 & 0.53 \\
AU & 282.30 & 2.65 & 2.66 & 1.73 & 1.58 & 0.86 & 0.70 & 0.58 & 0.86 & 0.90 \\
NA & 849.10 & 4.37 & 5.12 & 2.99 & 1.69 & 0.57 & 0.50 & 0.36 & 0.55 & 0.68 \\
SA & 394.97 & 2.85 & 3.34 & 2.05 & 1.19 & 0.60 & 0.68 & 0.51 & 0.61 & 0.78 \\
SAM & 445.08 & 2.57 & 2.80 & 2.48 & 2.08 & 0.74 & 0.52 & 0.45 & 0.72 & 0.87 \\
EA & 791.85 & 4.21 & 4.64 & 2.99 & 1.89 & 0.54 & 0.51 & 0.31 & 0.56 & 0.80 \\
\bottomrule
\end{tabular}
\end{table}

\clearpage
\begin{table}[!p]
\caption{Complete regional results for Finetune at a three-day forecast horizon. Stages and region abbreviations follow Appendix~\ref{app:regional-detailed}. Only observed regions are included.}
\label{tab:regional-finetune}
\centering
\footnotesize
\setlength{\tabcolsep}{4pt}
\renewcommand{\arraystretch}{1.02}
\begin{tabular}{llrrrrrrrrrr}
\toprule
 &  & \multicolumn{5}{c}{wRMSE $\downarrow$} & \multicolumn{5}{c}{ACC $\uparrow$} \\
\cmidrule(lr){3-7}\cmidrule(lr){8-12}
Stage & Region & Z500 & U10 & V10 & T850 & T2M & Z500 & U10 & V10 & T850 & T2M \\
\midrule
1 & EU & 1192.29 & 6.19 & 6.52 & 4.56 & 2.53 & 0.25 & 0.20 & 0.07 & 0.20 & 0.51 \\
\midrule
2 & EU & 1176.98 & 6.12 & 6.41 & 4.48 & 2.48 & 0.26 & 0.21 & 0.09 & 0.22 & 0.52 \\
 & AU & 311.60 & 2.93 & 2.92 & 1.90 & 1.64 & 0.84 & 0.64 & 0.51 & 0.84 & 0.90 \\
\midrule
3 & EU & 1167.39 & 6.04 & 6.36 & 4.47 & 2.48 & 0.28 & 0.22 & 0.09 & 0.21 & 0.52 \\
 & AU & 313.60 & 2.84 & 2.87 & 1.90 & 1.73 & 0.84 & 0.66 & 0.53 & 0.85 & 0.89 \\
 & NA & 923.39 & 4.80 & 5.64 & 3.25 & 1.76 & 0.51 & 0.42 & 0.26 & 0.48 & 0.67 \\
\midrule
4 & EU & 1167.40 & 5.96 & 6.34 & 4.44 & 2.46 & 0.29 & 0.24 & 0.09 & 0.22 & 0.52 \\
 & AU & 315.50 & 2.84 & 2.87 & 1.91 & 1.75 & 0.84 & 0.66 & 0.52 & 0.85 & 0.89 \\
 & NA & 901.18 & 4.71 & 5.52 & 3.21 & 1.79 & 0.53 & 0.43 & 0.28 & 0.49 & 0.67 \\
 & SA & 429.85 & 3.11 & 3.72 & 2.20 & 1.23 & 0.53 & 0.62 & 0.42 & 0.56 & 0.76 \\
\midrule
5 & EU & 1168.68 & 6.00 & 6.26 & 4.45 & 2.48 & 0.29 & 0.23 & 0.10 & 0.22 & 0.50 \\
 & AU & 314.11 & 2.83 & 2.83 & 1.87 & 1.79 & 0.84 & 0.67 & 0.53 & 0.85 & 0.88 \\
 & NA & 910.12 & 4.71 & 5.46 & 3.23 & 1.84 & 0.52 & 0.43 & 0.29 & 0.48 & 0.64 \\
 & SA & 430.22 & 3.07 & 3.66 & 2.22 & 1.35 & 0.52 & 0.62 & 0.43 & 0.55 & 0.73 \\
 & SAM & 487.07 & 2.82 & 3.09 & 2.67 & 2.21 & 0.68 & 0.42 & 0.34 & 0.68 & 0.85 \\
\midrule
6 & EU & 1166.94 & 5.88 & 6.20 & 4.40 & 2.57 & 0.30 & 0.24 & 0.09 & 0.22 & 0.49 \\
 & AU & 329.89 & 2.86 & 2.85 & 1.90 & 1.79 & 0.84 & 0.66 & 0.52 & 0.84 & 0.88 \\
 & NA & 892.74 & 4.63 & 5.35 & 3.22 & 1.96 & 0.53 & 0.44 & 0.30 & 0.48 & 0.61 \\
 & SA & 424.39 & 3.02 & 3.54 & 2.17 & 1.33 & 0.55 & 0.64 & 0.46 & 0.57 & 0.73 \\
 & SAM & 481.59 & 2.76 & 2.98 & 2.64 & 2.25 & 0.68 & 0.43 & 0.37 & 0.67 & 0.84 \\
 & EA & 858.55 & 4.64 & 4.98 & 3.23 & 2.05 & 0.46 & 0.42 & 0.24 & 0.50 & 0.78 \\
\bottomrule
\end{tabular}
\end{table}

\begin{table}[!p]
\caption{Complete regional results for EWC at a three-day forecast horizon. Stages and region abbreviations follow Appendix~\ref{app:regional-detailed}. Only observed regions are included.}
\label{tab:regional-ewc}
\centering
\footnotesize
\setlength{\tabcolsep}{4pt}
\renewcommand{\arraystretch}{1.02}
\begin{tabular}{llrrrrrrrrrr}
\toprule
 &  & \multicolumn{5}{c}{wRMSE $\downarrow$} & \multicolumn{5}{c}{ACC $\uparrow$} \\
\cmidrule(lr){3-7}\cmidrule(lr){8-12}
Stage & Region & Z500 & U10 & V10 & T850 & T2M & Z500 & U10 & V10 & T850 & T2M \\
\midrule
1 & EU & 1086.66 & 5.49 & 5.73 & 4.19 & 2.33 & 0.33 & 0.30 & 0.14 & 0.28 & 0.54 \\
\midrule
2 & EU & 1106.05 & 5.59 & 5.79 & 4.25 & 2.41 & 0.30 & 0.26 & 0.13 & 0.25 & 0.53 \\
 & AU & 290.93 & 2.69 & 2.70 & 1.77 & 1.56 & 0.85 & 0.69 & 0.58 & 0.86 & 0.90 \\
\midrule
3 & EU & 1173.41 & 5.76 & 5.87 & 4.53 & 3.01 & 0.25 & 0.23 & 0.10 & 0.18 & 0.39 \\
 & AU & 298.85 & 2.73 & 2.70 & 1.77 & 1.73 & 0.85 & 0.68 & 0.57 & 0.86 & 0.89 \\
 & NA & 839.05 & 4.40 & 5.05 & 3.00 & 1.79 & 0.59 & 0.49 & 0.37 & 0.55 & 0.64 \\
\midrule
4 & EU & 1169.46 & 5.77 & 5.83 & 4.46 & 3.00 & 0.25 & 0.22 & 0.11 & 0.20 & 0.39 \\
 & AU & 300.11 & 2.79 & 2.81 & 1.85 & 1.67 & 0.85 & 0.67 & 0.54 & 0.85 & 0.89 \\
 & NA & 847.71 & 4.42 & 5.07 & 3.11 & 1.99 & 0.58 & 0.49 & 0.36 & 0.52 & 0.62 \\
 & SA & 388.72 & 2.86 & 3.30 & 2.03 & 1.20 & 0.61 & 0.67 & 0.52 & 0.62 & 0.77 \\
\midrule
5 & EU & 1177.63 & 5.73 & 5.79 & 4.50 & 2.97 & 0.23 & 0.21 & 0.11 & 0.20 & 0.36 \\
 & AU & 317.17 & 2.81 & 2.88 & 1.96 & 1.94 & 0.85 & 0.65 & 0.51 & 0.83 & 0.86 \\
 & NA & 845.45 & 4.43 & 5.03 & 3.07 & 1.99 & 0.58 & 0.48 & 0.37 & 0.52 & 0.57 \\
 & SA & 389.61 & 2.90 & 3.31 & 2.19 & 1.59 & 0.61 & 0.66 & 0.51 & 0.59 & 0.72 \\
 & SAM & 449.88 & 2.58 & 2.81 & 2.51 & 2.19 & 0.72 & 0.51 & 0.44 & 0.70 & 0.85 \\
\midrule
6 & EU & 1148.10 & 5.66 & 5.82 & 4.46 & 2.62 & 0.24 & 0.25 & 0.09 & 0.19 & 0.42 \\
 & AU & 315.12 & 2.79 & 2.84 & 1.90 & 1.82 & 0.84 & 0.66 & 0.52 & 0.84 & 0.87 \\
 & NA & 840.25 & 4.46 & 5.05 & 3.04 & 1.86 & 0.58 & 0.48 & 0.36 & 0.53 & 0.63 \\
 & SA & 394.07 & 2.93 & 3.37 & 2.19 & 1.48 & 0.60 & 0.65 & 0.49 & 0.58 & 0.74 \\
 & SAM & 450.02 & 2.62 & 2.84 & 2.58 & 2.27 & 0.72 & 0.49 & 0.42 & 0.69 & 0.84 \\
 & EA & 757.95 & 4.13 & 4.41 & 2.95 & 1.95 & 0.57 & 0.53 & 0.37 & 0.57 & 0.78 \\
\bottomrule
\end{tabular}
\end{table}

\clearpage
\begin{table}[!p]
\caption{Complete regional results for L2P at a three-day forecast horizon. Stages and region abbreviations follow Appendix~\ref{app:regional-detailed}. Only observed regions are included.}
\label{tab:regional-l2p}
\centering
\footnotesize
\setlength{\tabcolsep}{4pt}
\renewcommand{\arraystretch}{1.02}
\begin{tabular}{llrrrrrrrrrr}
\toprule
 &  & \multicolumn{5}{c}{wRMSE $\downarrow$} & \multicolumn{5}{c}{ACC $\uparrow$} \\
\cmidrule(lr){3-7}\cmidrule(lr){8-12}
Stage & Region & Z500 & U10 & V10 & T850 & T2M & Z500 & U10 & V10 & T850 & T2M \\
\midrule
1 & EU & 1091.69 & 5.52 & 5.71 & 4.23 & 2.35 & 0.32 & 0.29 & 0.13 & 0.26 & 0.54 \\
\midrule
2 & EU & 1403.15 & 5.90 & 5.85 & 5.74 & 4.34 & 0.09 & 0.17 & 0.08 & 0.12 & 0.22 \\
 & AU & 304.19 & 2.82 & 2.82 & 1.84 & 1.74 & 0.84 & 0.65 & 0.51 & 0.85 & 0.87 \\
\midrule
3 & EU & 1234.15 & 5.83 & 5.77 & 4.85 & 4.02 & 0.16 & 0.19 & 0.12 & 0.10 & 0.15 \\
 & AU & 423.89 & 3.17 & 3.10 & 2.56 & 3.36 & 0.74 & 0.60 & 0.43 & 0.75 & 0.71 \\
 & NA & 850.43 & 4.47 & 5.07 & 3.06 & 1.75 & 0.57 & 0.47 & 0.34 & 0.52 & 0.66 \\
\midrule
4 & EU & 1518.46 & 6.14 & 5.87 & 5.91 & 6.30 & 0.06 & 0.13 & 0.08 & 0.04 & 0.14 \\
 & AU & 420.80 & 3.18 & 3.12 & 2.43 & 2.95 & 0.75 & 0.55 & 0.40 & 0.76 & 0.68 \\
 & NA & 962.15 & 4.80 & 5.37 & 3.67 & 3.46 & 0.47 & 0.37 & 0.25 & 0.33 & 0.31 \\
 & SA & 394.25 & 2.88 & 3.33 & 2.07 & 1.29 & 0.60 & 0.66 & 0.50 & 0.60 & 0.74 \\
\midrule
5 & EU & 1323.99 & 6.21 & 5.92 & 4.96 & 4.13 & 0.12 & 0.16 & 0.10 & 0.13 & 0.19 \\
 & AU & 432.86 & 3.18 & 3.16 & 2.54 & 3.34 & 0.76 & 0.53 & 0.36 & 0.74 & 0.61 \\
 & NA & 980.03 & 5.05 & 5.43 & 3.90 & 3.42 & 0.43 & 0.36 & 0.22 & 0.29 & 0.27 \\
 & SA & 470.03 & 3.38 & 3.61 & 2.80 & 1.99 & 0.45 & 0.50 & 0.41 & 0.33 & 0.49 \\
 & SAM & 459.18 & 2.66 & 2.87 & 2.56 & 2.26 & 0.70 & 0.45 & 0.39 & 0.69 & 0.84 \\
\midrule
6 & EU & 1165.71 & 5.86 & 5.92 & 4.59 & 3.52 & 0.22 & 0.16 & 0.10 & 0.14 & 0.16 \\
 & AU & 602.79 & 3.37 & 3.18 & 3.12 & 4.07 & 0.60 & 0.48 & 0.35 & 0.60 & 0.45 \\
 & NA & 934.53 & 4.94 & 5.32 & 3.53 & 3.48 & 0.51 & 0.33 & 0.25 & 0.39 & 0.29 \\
 & SA & 438.27 & 3.50 & 3.64 & 2.56 & 2.61 & 0.50 & 0.49 & 0.37 & 0.42 & 0.41 \\
 & SAM & 530.90 & 2.81 & 3.00 & 2.91 & 3.63 & 0.64 & 0.38 & 0.33 & 0.61 & 0.64 \\
 & EA & 764.10 & 4.19 & 4.43 & 3.00 & 2.00 & 0.56 & 0.51 & 0.36 & 0.55 & 0.77 \\
\bottomrule
\end{tabular}
\end{table}

\begin{table}[!p]
\caption{Complete regional results for DualPrompt at a three-day forecast horizon. Stages and region abbreviations follow Appendix~\ref{app:regional-detailed}. Only observed regions are included.}
\label{tab:regional-dualprompt}
\centering
\footnotesize
\setlength{\tabcolsep}{4pt}
\renewcommand{\arraystretch}{1.02}
\begin{tabular}{llrrrrrrrrrr}
\toprule
 &  & \multicolumn{5}{c}{wRMSE $\downarrow$} & \multicolumn{5}{c}{ACC $\uparrow$} \\
\cmidrule(lr){3-7}\cmidrule(lr){8-12}
Stage & Region & Z500 & U10 & V10 & T850 & T2M & Z500 & U10 & V10 & T850 & T2M \\
\midrule
1 & EU & 1125.22 & 5.62 & 5.74 & 4.33 & 2.52 & 0.27 & 0.25 & 0.11 & 0.22 & 0.46 \\
\midrule
2 & EU & 2176.85 & 6.35 & 5.98 & 8.14 & 7.78 & 0.03 & 0.08 & 0.04 & 0.06 & 0.19 \\
 & AU & 311.34 & 2.90 & 2.90 & 1.88 & 1.88 & 0.84 & 0.63 & 0.47 & 0.84 & 0.85 \\
\midrule
3 & EU & 1270.86 & 5.92 & 5.86 & 5.08 & 4.27 & 0.12 & 0.16 & 0.06 & 0.07 & 0.15 \\
 & AU & 614.21 & 3.16 & 3.07 & 3.35 & 4.24 & 0.55 & 0.56 & 0.40 & 0.56 & 0.43 \\
 & NA & 864.41 & 4.54 & 5.09 & 3.13 & 1.88 & 0.56 & 0.45 & 0.33 & 0.50 & 0.60 \\
\midrule
4 & EU & 1908.13 & 6.04 & 5.93 & 6.50 & 7.03 & 0.02 & 0.11 & 0.04 & 0.03 & 0.13 \\
 & AU & 559.80 & 3.36 & 3.26 & 3.12 & 3.74 & 0.54 & 0.47 & 0.33 & 0.59 & 0.41 \\
 & NA & 1155.17 & 4.84 & 5.39 & 4.21 & 3.88 & 0.31 & 0.36 & 0.24 & 0.22 & 0.21 \\
 & SA & 395.90 & 2.89 & 3.33 & 2.08 & 1.31 & 0.60 & 0.66 & 0.50 & 0.60 & 0.73 \\
\midrule
5 & EU & 1801.82 & 6.24 & 5.93 & 5.40 & 4.97 & 0.02 & 0.06 & 0.04 & 0.08 & 0.14 \\
 & AU & 463.03 & 3.47 & 3.30 & 2.57 & 3.37 & 0.73 & 0.41 & 0.27 & 0.72 & 0.59 \\
 & NA & 1106.93 & 5.04 & 5.46 & 3.96 & 3.84 & 0.30 & 0.29 & 0.20 & 0.30 & 0.20 \\
 & SA & 489.73 & 3.58 & 3.64 & 2.65 & 2.47 & 0.41 & 0.42 & 0.38 & 0.39 & 0.38 \\
 & SAM & 460.71 & 2.69 & 2.89 & 2.57 & 2.37 & 0.70 & 0.43 & 0.38 & 0.68 & 0.81 \\
\midrule
6 & EU & 1242.65 & 5.93 & 5.88 & 4.69 & 3.45 & 0.15 & 0.12 & 0.07 & 0.10 & 0.23 \\
 & AU & 573.78 & 3.67 & 3.43 & 3.37 & 3.98 & 0.53 & 0.36 & 0.23 & 0.58 & 0.44 \\
 & NA & 989.18 & 5.07 & 5.45 & 3.63 & 3.18 & 0.48 & 0.30 & 0.21 & 0.38 & 0.29 \\
 & SA & 464.82 & 3.99 & 3.77 & 2.67 & 2.61 & 0.43 & 0.40 & 0.32 & 0.40 & 0.27 \\
 & SAM & 642.01 & 2.94 & 3.04 & 3.27 & 4.28 & 0.56 & 0.32 & 0.30 & 0.56 & 0.52 \\
 & EA & 760.80 & 4.20 & 4.43 & 2.98 & 2.01 & 0.57 & 0.51 & 0.35 & 0.55 & 0.76 \\
\bottomrule
\end{tabular}
\end{table}

\clearpage
\begin{table}[!p]
\caption{Complete regional results for CODA-Prompt at a three-day forecast horizon. Stages and region abbreviations follow Appendix~\ref{app:regional-detailed}. Only observed regions are included.}
\label{tab:regional-codaprompt}
\centering
\footnotesize
\setlength{\tabcolsep}{4pt}
\renewcommand{\arraystretch}{1.02}
\begin{tabular}{llrrrrrrrrrr}
\toprule
 &  & \multicolumn{5}{c}{wRMSE $\downarrow$} & \multicolumn{5}{c}{ACC $\uparrow$} \\
\cmidrule(lr){3-7}\cmidrule(lr){8-12}
Stage & Region & Z500 & U10 & V10 & T850 & T2M & Z500 & U10 & V10 & T850 & T2M \\
\midrule
1 & EU & 1105.98 & 5.54 & 5.73 & 4.29 & 2.43 & 0.31 & 0.27 & 0.12 & 0.24 & 0.51 \\
\midrule
2 & EU & 1601.10 & 5.83 & 5.87 & 6.33 & 5.70 & 0.08 & 0.21 & 0.08 & 0.08 & 0.24 \\
 & AU & 313.20 & 2.92 & 2.92 & 1.91 & 1.86 & 0.83 & 0.62 & 0.46 & 0.83 & 0.85 \\
\midrule
3 & EU & 1239.96 & 5.91 & 5.99 & 4.93 & 3.91 & 0.17 & 0.15 & 0.07 & 0.11 & 0.18 \\
 & AU & 527.78 & 3.32 & 3.09 & 3.05 & 3.79 & 0.68 & 0.55 & 0.41 & 0.72 & 0.63 \\
 & NA & 866.61 & 4.53 & 5.10 & 3.10 & 1.80 & 0.55 & 0.45 & 0.33 & 0.50 & 0.63 \\
\midrule
4 & EU & 1622.84 & 6.11 & 6.01 & 5.97 & 5.96 & 0.04 & 0.10 & 0.06 & 0.04 & 0.15 \\
 & AU & 432.81 & 3.39 & 3.34 & 2.53 & 3.19 & 0.71 & 0.49 & 0.32 & 0.74 & 0.58 \\
 & NA & 1065.73 & 4.90 & 5.39 & 3.77 & 3.38 & 0.34 & 0.35 & 0.24 & 0.28 & 0.23 \\
 & SA & 397.36 & 2.91 & 3.35 & 2.10 & 1.31 & 0.59 & 0.66 & 0.49 & 0.59 & 0.73 \\
\midrule
5 & EU & 1564.44 & 6.23 & 6.20 & 5.67 & 4.17 & 0.06 & 0.09 & 0.06 & 0.12 & 0.22 \\
 & AU & 447.58 & 3.38 & 3.29 & 2.65 & 3.35 & 0.74 & 0.44 & 0.28 & 0.73 & 0.59 \\
 & NA & 997.76 & 5.00 & 5.57 & 3.92 & 3.35 & 0.38 & 0.32 & 0.21 & 0.30 & 0.24 \\
 & SA & 475.19 & 3.39 & 3.60 & 2.62 & 2.16 & 0.42 & 0.49 & 0.40 & 0.36 & 0.43 \\
 & SAM & 461.66 & 2.68 & 2.88 & 2.58 & 2.35 & 0.71 & 0.44 & 0.39 & 0.68 & 0.83 \\
\midrule
6 & EU & 1234.02 & 5.90 & 5.99 & 4.69 & 3.47 & 0.17 & 0.15 & 0.07 & 0.13 & 0.22 \\
 & AU & 583.61 & 3.58 & 3.39 & 3.00 & 3.59 & 0.55 & 0.39 & 0.25 & 0.64 & 0.56 \\
 & NA & 1040.92 & 5.22 & 5.49 & 3.75 & 3.02 & 0.46 & 0.28 & 0.20 & 0.35 & 0.33 \\
 & SA & 492.47 & 3.65 & 3.70 & 2.68 & 2.66 & 0.36 & 0.47 & 0.34 & 0.37 & 0.30 \\
 & SAM & 594.56 & 2.90 & 3.07 & 3.10 & 3.80 & 0.61 & 0.33 & 0.30 & 0.60 & 0.64 \\
 & EA & 768.95 & 4.21 & 4.46 & 3.00 & 2.02 & 0.56 & 0.50 & 0.34 & 0.54 & 0.76 \\
\bottomrule
\end{tabular}
\end{table}

\begin{table}[!p]
\caption{Complete regional results for SimpleCIL at a three-day forecast horizon. Stages and region abbreviations follow Appendix~\ref{app:regional-detailed}. Only observed regions are included.}
\label{tab:regional-simplecil}
\centering
\footnotesize
\setlength{\tabcolsep}{4pt}
\renewcommand{\arraystretch}{1.02}
\begin{tabular}{llrrrrrrrrrr}
\toprule
 &  & \multicolumn{5}{c}{wRMSE $\downarrow$} & \multicolumn{5}{c}{ACC $\uparrow$} \\
\cmidrule(lr){3-7}\cmidrule(lr){8-12}
Stage & Region & Z500 & U10 & V10 & T850 & T2M & Z500 & U10 & V10 & T850 & T2M \\
\midrule
1 & EU & 1254.74 & 5.80 & 5.83 & 4.58 & 3.00 & 0.11 & 0.16 & 0.04 & 0.11 & 0.32 \\
\midrule
2 & EU & 1254.74 & 5.80 & 5.83 & 4.58 & 3.00 & 0.11 & 0.16 & 0.04 & 0.11 & 0.32 \\
 & AU & 373.50 & 3.39 & 3.22 & 2.26 & 2.38 & 0.75 & 0.44 & 0.23 & 0.75 & 0.74 \\
\midrule
3 & EU & 1254.74 & 5.80 & 5.83 & 4.58 & 3.00 & 0.11 & 0.16 & 0.04 & 0.11 & 0.32 \\
 & AU & 373.50 & 3.39 & 3.22 & 2.26 & 2.38 & 0.75 & 0.44 & 0.23 & 0.75 & 0.74 \\
 & NA & 974.04 & 4.91 & 5.34 & 3.46 & 2.20 & 0.39 & 0.30 & 0.19 & 0.33 & 0.42 \\
\midrule
4 & EU & 1254.74 & 5.80 & 5.83 & 4.58 & 3.00 & 0.11 & 0.16 & 0.04 & 0.11 & 0.32 \\
 & AU & 373.50 & 3.39 & 3.22 & 2.26 & 2.38 & 0.75 & 0.44 & 0.23 & 0.75 & 0.74 \\
 & NA & 974.04 & 4.91 & 5.34 & 3.46 & 2.20 & 0.39 & 0.30 & 0.19 & 0.33 & 0.42 \\
 & SA & 435.67 & 3.28 & 3.59 & 2.31 & 1.58 & 0.49 & 0.53 & 0.37 & 0.48 & 0.54 \\
\midrule
5 & EU & 1254.74 & 5.80 & 5.83 & 4.58 & 3.00 & 0.11 & 0.16 & 0.04 & 0.11 & 0.32 \\
 & AU & 373.50 & 3.39 & 3.22 & 2.26 & 2.38 & 0.75 & 0.44 & 0.23 & 0.75 & 0.74 \\
 & NA & 974.04 & 4.91 & 5.34 & 3.46 & 2.20 & 0.39 & 0.30 & 0.19 & 0.33 & 0.42 \\
 & SA & 435.67 & 3.28 & 3.59 & 2.31 & 1.58 & 0.49 & 0.53 & 0.37 & 0.48 & 0.54 \\
 & SAM & 534.26 & 3.06 & 3.15 & 2.91 & 3.20 & 0.61 & 0.19 & 0.15 & 0.59 & 0.66 \\
\midrule
6 & EU & 1254.74 & 5.80 & 5.83 & 4.58 & 3.00 & 0.11 & 0.16 & 0.04 & 0.11 & 0.32 \\
 & AU & 373.50 & 3.39 & 3.22 & 2.26 & 2.38 & 0.75 & 0.44 & 0.23 & 0.75 & 0.74 \\
 & NA & 974.04 & 4.91 & 5.34 & 3.46 & 2.20 & 0.39 & 0.30 & 0.19 & 0.33 & 0.42 \\
 & SA & 435.67 & 3.28 & 3.59 & 2.31 & 1.58 & 0.49 & 0.53 & 0.37 & 0.48 & 0.54 \\
 & SAM & 534.26 & 3.06 & 3.15 & 2.91 & 3.20 & 0.61 & 0.19 & 0.15 & 0.59 & 0.66 \\
 & EA & 934.78 & 4.79 & 4.74 & 3.61 & 3.03 & 0.31 & 0.27 & 0.16 & 0.30 & 0.43 \\
\bottomrule
\end{tabular}
\end{table}

\clearpage
\begin{table}[!p]
\caption{Complete regional results for CPrompt at a three-day forecast horizon. Stages and region abbreviations follow Appendix~\ref{app:regional-detailed}. Only observed regions are included.}
\label{tab:regional-cprompt}
\centering
\footnotesize
\setlength{\tabcolsep}{4pt}
\renewcommand{\arraystretch}{1.02}
\begin{tabular}{llrrrrrrrrrr}
\toprule
 &  & \multicolumn{5}{c}{wRMSE $\downarrow$} & \multicolumn{5}{c}{ACC $\uparrow$} \\
\cmidrule(lr){3-7}\cmidrule(lr){8-12}
Stage & Region & Z500 & U10 & V10 & T850 & T2M & Z500 & U10 & V10 & T850 & T2M \\
\midrule
1 & EU & 1185.81 & 5.89 & 6.15 & 4.54 & 2.60 & 0.20 & 0.19 & 0.03 & 0.18 & 0.48 \\
\midrule
2 & EU & 2423.19 & 10.30 & 10.52 & 9.52 & 8.91 & 0.03 & 0.03 & 0.01 & 0.03 & 0.08 \\
 & AU & 329.29 & 3.10 & 3.07 & 1.97 & 1.86 & 0.82 & 0.58 & 0.42 & 0.83 & 0.87 \\
\midrule
3 & EU & 1346.28 & 6.35 & 6.39 & 5.28 & 4.35 & 0.09 & 0.11 & 0.03 & 0.04 & 0.12 \\
 & AU & 1223.82 & 4.43 & 4.04 & 7.87 & 8.24 & 0.42 & 0.33 & 0.25 & 0.24 & 0.18 \\
 & NA & 937.09 & 4.91 & 5.66 & 3.41 & 2.07 & 0.48 & 0.36 & 0.21 & 0.42 & 0.54 \\
\midrule
4 & EU & 2387.10 & 12.99 & 14.69 & 10.71 & 9.38 & -0.03 & 0.00 & 0.01 & -0.01 & 0.01 \\
 & AU & 1111.82 & 7.39 & 7.78 & 5.75 & 5.58 & 0.25 & 0.10 & 0.01 & 0.24 & 0.16 \\
 & NA & 1822.92 & 10.09 & 11.99 & 7.79 & 6.37 & 0.10 & 0.07 & 0.03 & 0.09 & 0.05 \\
 & SA & 447.94 & 3.25 & 3.72 & 2.26 & 1.37 & 0.48 & 0.56 & 0.38 & 0.52 & 0.70 \\
\midrule
5 & EU & 3241.84 & 23.83 & 22.55 & 14.80 & 16.88 & 0.02 & -0.03 & -0.02 & 0.03 & 0.02 \\
 & AU & 528.15 & 4.37 & 4.06 & 3.22 & 3.63 & 0.65 & 0.22 & 0.12 & 0.62 & 0.56 \\
 & NA & 2304.35 & 13.17 & 13.74 & 10.52 & 10.26 & 0.03 & 0.01 & 0.01 & 0.01 & 0.02 \\
 & SA & 899.90 & 5.26 & 5.04 & 4.28 & 4.28 & 0.15 & 0.14 & 0.09 & 0.19 & 0.19 \\
 & SAM & 492.78 & 2.91 & 3.11 & 2.71 & 2.42 & 0.66 & 0.35 & 0.28 & 0.65 & 0.82 \\
\midrule
6 & EU & 1438.38 & 6.98 & 6.84 & 5.38 & 4.19 & 0.09 & 0.06 & 0.01 & 0.03 & 0.16 \\
 & AU & 885.74 & 4.80 & 4.44 & 4.81 & 4.88 & 0.34 & 0.17 & 0.06 & 0.33 & 0.28 \\
 & NA & 1057.52 & 5.78 & 6.22 & 4.10 & 3.82 & 0.40 & 0.20 & 0.10 & 0.25 & 0.18 \\
 & SA & 570.68 & 4.40 & 4.37 & 3.02 & 2.66 & 0.32 & 0.23 & 0.18 & 0.28 & 0.29 \\
 & SAM & 938.18 & 4.20 & 3.89 & 4.42 & 5.46 & 0.34 & 0.14 & 0.13 & 0.31 & 0.34 \\
 & EA & 826.41 & 4.52 & 4.87 & 3.26 & 2.33 & 0.48 & 0.42 & 0.21 & 0.46 & 0.68 \\
\bottomrule
\end{tabular}
\end{table}

\begin{table}[!p]
\caption{Complete regional results for SD-LoRA at a three-day forecast horizon. Stages and region abbreviations follow Appendix~\ref{app:regional-detailed}. Only observed regions are included.}
\label{tab:regional-sdlora}
\centering
\footnotesize
\setlength{\tabcolsep}{4pt}
\renewcommand{\arraystretch}{1.02}
\begin{tabular}{llrrrrrrrrrr}
\toprule
 &  & \multicolumn{5}{c}{wRMSE $\downarrow$} & \multicolumn{5}{c}{ACC $\uparrow$} \\
\cmidrule(lr){3-7}\cmidrule(lr){8-12}
Stage & Region & Z500 & U10 & V10 & T850 & T2M & Z500 & U10 & V10 & T850 & T2M \\
\midrule
1 & EU & 1158.25 & 5.70 & 6.08 & 4.43 & 2.51 & 0.28 & 0.26 & 0.11 & 0.22 & 0.50 \\
\midrule
2 & EU & 2021.43 & 7.40 & 6.09 & 7.02 & 7.17 & -0.03 & 0.01 & 0.00 & 0.01 & 0.05 \\
 & AU & 298.06 & 2.85 & 2.83 & 1.86 & 1.61 & 0.85 & 0.65 & 0.54 & 0.85 & 0.90 \\
\midrule
3 & EU & 1292.51 & 6.21 & 5.94 & 4.92 & 4.42 & 0.17 & 0.14 & 0.05 & 0.09 & 0.17 \\
 & AU & 679.83 & 4.36 & 3.63 & 4.13 & 5.20 & 0.41 & 0.11 & 0.01 & 0.33 & 0.26 \\
 & NA & 940.21 & 4.80 & 5.61 & 3.25 & 1.84 & 0.50 & 0.43 & 0.27 & 0.48 & 0.64 \\
\midrule
4 & EU & 1834.05 & 7.11 & 6.18 & 6.02 & 4.85 & -0.02 & 0.01 & -0.01 & 0.00 & 0.12 \\
 & AU & 484.71 & 4.24 & 3.58 & 3.64 & 4.71 & 0.61 & 0.26 & 0.11 & 0.57 & 0.33 \\
 & NA & 1177.77 & 5.77 & 5.87 & 4.01 & 3.25 & 0.24 & 0.17 & 0.12 & 0.18 & 0.13 \\
 & SA & 421.19 & 3.00 & 3.52 & 2.17 & 1.32 & 0.55 & 0.64 & 0.46 & 0.57 & 0.73 \\
\midrule
5 & EU & 2157.74 & 7.07 & 6.44 & 7.41 & 6.99 & 0.01 & 0.03 & 0.00 & 0.05 & 0.12 \\
 & AU & 554.57 & 3.65 & 3.55 & 2.90 & 3.91 & 0.69 & 0.33 & 0.19 & 0.67 & 0.48 \\
 & NA & 1137.50 & 5.16 & 5.89 & 4.04 & 3.35 & 0.31 & 0.26 & 0.09 & 0.26 & 0.20 \\
 & SA & 546.64 & 4.08 & 4.06 & 2.87 & 2.87 & 0.41 & 0.25 & 0.16 & 0.25 & 0.30 \\
 & SAM & 495.49 & 2.76 & 3.01 & 2.71 & 2.39 & 0.68 & 0.44 & 0.36 & 0.66 & 0.83 \\
\midrule
6 & EU & 1290.15 & 6.07 & 5.93 & 4.69 & 3.27 & 0.16 & 0.15 & 0.06 & 0.10 & 0.24 \\
 & AU & 759.96 & 4.38 & 4.04 & 3.99 & 5.28 & 0.50 & 0.12 & -0.01 & 0.42 & 0.25 \\
 & NA & 1191.81 & 5.75 & 6.06 & 4.03 & 3.54 & 0.30 & 0.23 & 0.11 & 0.24 & 0.14 \\
 & SA & 509.72 & 4.71 & 4.19 & 2.82 & 2.58 & 0.39 & 0.17 & 0.16 & 0.29 & 0.23 \\
 & SAM & 1598.03 & 5.19 & 3.72 & 5.61 & 7.00 & 0.32 & 0.07 & -0.01 & 0.34 & 0.33 \\
 & EA & 845.11 & 4.54 & 4.96 & 3.19 & 2.07 & 0.48 & 0.44 & 0.25 & 0.51 & 0.76 \\
\bottomrule
\end{tabular}
\end{table}

\clearpage
\begin{table}[!p]
\caption{Complete regional results for InfLoRA at a three-day forecast horizon. Stages and region abbreviations follow Appendix~\ref{app:regional-detailed}. Only observed regions are included.}
\label{tab:regional-infolora}
\centering
\footnotesize
\setlength{\tabcolsep}{4pt}
\renewcommand{\arraystretch}{1.02}
\begin{tabular}{llrrrrrrrrrr}
\toprule
 &  & \multicolumn{5}{c}{wRMSE $\downarrow$} & \multicolumn{5}{c}{ACC $\uparrow$} \\
\cmidrule(lr){3-7}\cmidrule(lr){8-12}
Stage & Region & Z500 & U10 & V10 & T850 & T2M & Z500 & U10 & V10 & T850 & T2M \\
\midrule
1 & EU & 1103.55 & 5.53 & 5.82 & 4.25 & 2.43 & 0.33 & 0.29 & 0.12 & 0.26 & 0.51 \\
\midrule
2 & EU & 1130.81 & 5.65 & 5.82 & 4.32 & 2.72 & 0.28 & 0.25 & 0.07 & 0.23 & 0.43 \\
 & AU & 298.64 & 2.74 & 2.74 & 1.82 & 1.72 & 0.85 & 0.67 & 0.55 & 0.85 & 0.88 \\
\midrule
3 & EU & 1210.30 & 5.92 & 6.04 & 4.74 & 3.57 & 0.24 & 0.22 & 0.07 & 0.14 & 0.24 \\
 & AU & 321.19 & 2.95 & 2.92 & 2.01 & 2.00 & 0.83 & 0.62 & 0.48 & 0.84 & 0.86 \\
 & NA & 858.78 & 4.53 & 5.10 & 3.09 & 2.05 & 0.57 & 0.46 & 0.35 & 0.51 & 0.51 \\
\midrule
4 & EU & 1279.99 & 6.08 & 5.99 & 5.04 & 3.89 & 0.17 & 0.19 & 0.06 & 0.07 & 0.20 \\
 & AU & 336.02 & 3.24 & 3.18 & 2.20 & 2.27 & 0.82 & 0.53 & 0.39 & 0.81 & 0.84 \\
 & NA & 974.11 & 4.75 & 5.31 & 3.51 & 2.31 & 0.52 & 0.42 & 0.28 & 0.40 & 0.39 \\
 & SA & 396.33 & 2.89 & 3.35 & 2.12 & 1.36 & 0.60 & 0.66 & 0.50 & 0.59 & 0.70 \\
\midrule
5 & EU & 1213.37 & 5.88 & 5.99 & 4.62 & 3.21 & 0.19 & 0.18 & 0.07 & 0.12 & 0.29 \\
 & AU & 421.98 & 3.15 & 3.11 & 2.26 & 2.83 & 0.80 & 0.55 & 0.39 & 0.79 & 0.70 \\
 & NA & 921.20 & 4.61 & 5.23 & 3.50 & 2.36 & 0.54 & 0.43 & 0.28 & 0.45 & 0.38 \\
 & SA & 440.66 & 3.42 & 3.55 & 2.40 & 1.73 & 0.55 & 0.49 & 0.41 & 0.46 & 0.49 \\
 & SAM & 458.35 & 2.64 & 2.84 & 2.56 & 2.33 & 0.72 & 0.47 & 0.42 & 0.70 & 0.83 \\
\midrule
6 & EU & 1227.14 & 5.82 & 5.88 & 4.61 & 3.44 & 0.21 & 0.19 & 0.06 & 0.12 & 0.31 \\
 & AU & 424.85 & 3.19 & 3.29 & 2.67 & 2.86 & 0.76 & 0.53 & 0.31 & 0.75 & 0.71 \\
 & NA & 931.34 & 4.76 & 5.40 & 3.41 & 2.61 & 0.53 & 0.38 & 0.25 & 0.44 & 0.38 \\
 & SA & 458.38 & 3.40 & 3.60 & 2.39 & 2.11 & 0.51 & 0.54 & 0.39 & 0.47 & 0.42 \\
 & SAM & 500.82 & 2.97 & 3.12 & 3.04 & 3.29 & 0.68 & 0.34 & 0.27 & 0.64 & 0.71 \\
 & EA & 772.94 & 4.19 & 4.50 & 3.03 & 2.11 & 0.54 & 0.51 & 0.34 & 0.54 & 0.74 \\
\bottomrule
\end{tabular}
\end{table}

\begin{table}[!p]
\caption{Complete regional results for GUST (Ours) at a three-day forecast horizon. Stages and region abbreviations follow Appendix~\ref{app:regional-detailed}. Only observed regions are included.}
\label{tab:regional-ours}
\centering
\footnotesize
\setlength{\tabcolsep}{4pt}
\renewcommand{\arraystretch}{1.02}
\begin{tabular}{llrrrrrrrrrr}
\toprule
 &  & \multicolumn{5}{c}{wRMSE $\downarrow$} & \multicolumn{5}{c}{ACC $\uparrow$} \\
\cmidrule(lr){3-7}\cmidrule(lr){8-12}
Stage & Region & Z500 & U10 & V10 & T850 & T2M & Z500 & U10 & V10 & T850 & T2M \\
\midrule
1 & EU & 1085.55 & 5.47 & 5.75 & 4.22 & 2.39 & 0.32 & 0.30 & 0.14 & 0.25 & 0.52 \\
\midrule
2 & EU & 1127.69 & 5.59 & 5.80 & 4.36 & 2.48 & 0.28 & 0.25 & 0.11 & 0.21 & 0.50 \\
 & AU & 288.85 & 2.70 & 2.72 & 1.79 & 1.56 & 0.86 & 0.69 & 0.58 & 0.86 & 0.90 \\
\midrule
3 & EU & 1162.08 & 5.73 & 5.87 & 4.56 & 3.07 & 0.25 & 0.25 & 0.09 & 0.15 & 0.37 \\
 & AU & 296.89 & 2.75 & 2.77 & 1.83 & 1.68 & 0.85 & 0.68 & 0.56 & 0.85 & 0.89 \\
 & NA & 856.09 & 4.46 & 5.12 & 3.03 & 1.80 & 0.57 & 0.48 & 0.35 & 0.53 & 0.64 \\
\midrule
4 & EU & 1169.86 & 5.73 & 5.84 & 4.65 & 3.38 & 0.24 & 0.24 & 0.09 & 0.16 & 0.35 \\
 & AU & 303.63 & 2.80 & 2.85 & 1.88 & 1.71 & 0.85 & 0.66 & 0.53 & 0.84 & 0.88 \\
 & NA & 871.35 & 4.49 & 5.15 & 3.21 & 2.05 & 0.56 & 0.47 & 0.34 & 0.51 & 0.61 \\
 & SA & 390.15 & 2.87 & 3.30 & 2.03 & 1.19 & 0.61 & 0.67 & 0.52 & 0.62 & 0.77 \\
\midrule
5 & EU & 1182.01 & 5.72 & 5.83 & 4.55 & 3.15 & 0.23 & 0.23 & 0.10 & 0.17 & 0.34 \\
 & AU & 325.78 & 2.83 & 2.89 & 1.91 & 1.92 & 0.83 & 0.65 & 0.50 & 0.83 & 0.86 \\
 & NA & 879.26 & 4.51 & 5.13 & 3.16 & 2.09 & 0.55 & 0.45 & 0.33 & 0.48 & 0.53 \\
 & SA & 392.63 & 2.92 & 3.33 & 2.25 & 1.67 & 0.61 & 0.65 & 0.51 & 0.58 & 0.71 \\
 & SAM & 449.90 & 2.59 & 2.84 & 2.50 & 2.15 & 0.73 & 0.50 & 0.44 & 0.71 & 0.85 \\
\midrule
6 & EU & 1161.19 & 5.73 & 5.88 & 4.44 & 2.64 & 0.25 & 0.23 & 0.09 & 0.18 & 0.42 \\
 & AU & 329.51 & 2.85 & 2.91 & 1.95 & 1.84 & 0.83 & 0.65 & 0.50 & 0.84 & 0.87 \\
 & NA & 866.33 & 4.55 & 5.16 & 3.07 & 1.93 & 0.56 & 0.45 & 0.33 & 0.51 & 0.61 \\
 & SA & 404.85 & 3.00 & 3.42 & 2.23 & 1.42 & 0.58 & 0.63 & 0.47 & 0.56 & 0.72 \\
 & SAM & 456.92 & 2.65 & 2.89 & 2.60 & 2.24 & 0.72 & 0.48 & 0.42 & 0.69 & 0.84 \\
 & EA & 786.52 & 4.21 & 4.57 & 2.99 & 1.96 & 0.54 & 0.51 & 0.33 & 0.56 & 0.78 \\
\bottomrule
\end{tabular}
\end{table}

\section{Detailed Results for Climate-Projection Continual Learning}
\label{app:climate-detailed}
\begin{figure}[!ht]
\centering
\includegraphics[width=\linewidth]{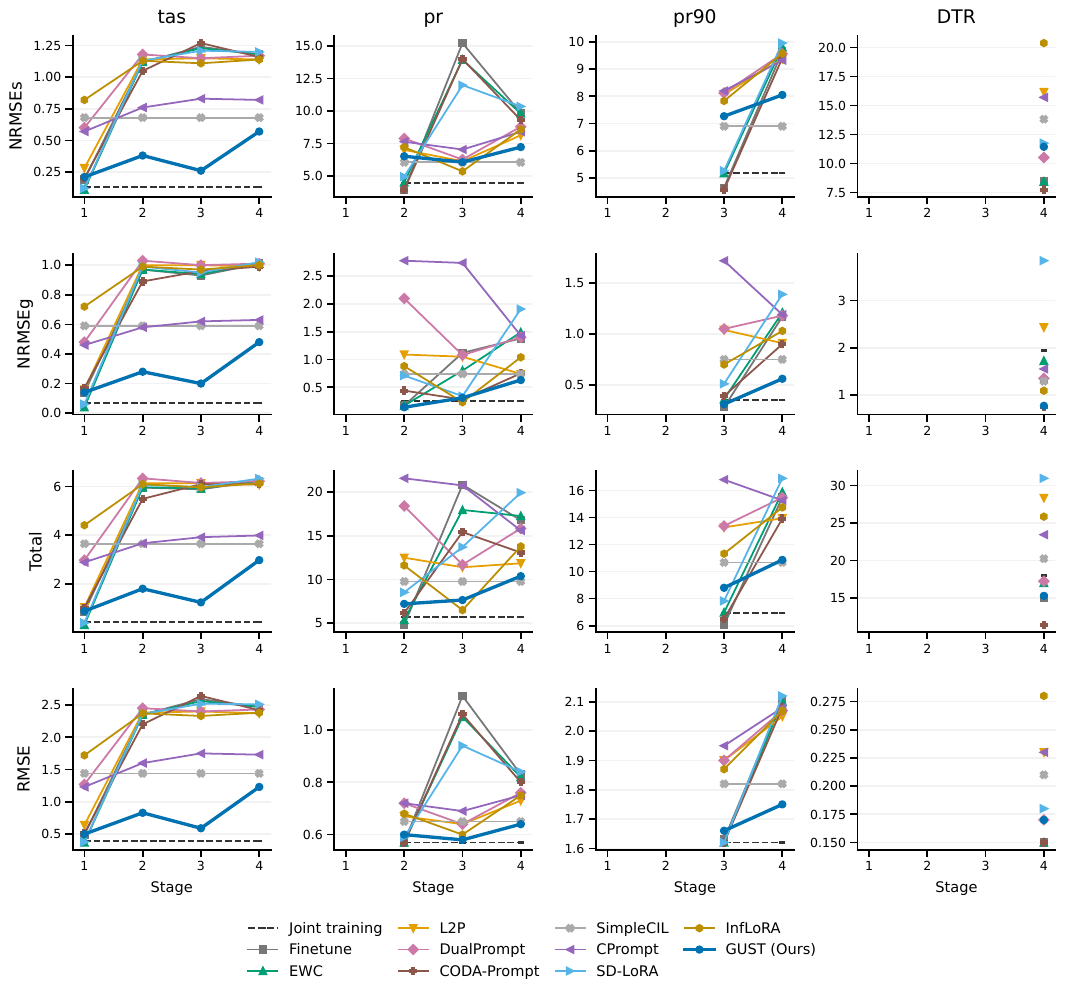}
\caption{Climate-projection performance across learning stages. Columns correspond to prediction targets; rows correspond to metrics. Each panel has its own vertical scale. Trajectories start at acquisition, so DTR has a single observed stage. Dashed lines indicate fixed offline joint-training references over observed stages. Initial performance varies across methods; absolute scores alone do not isolate forgetting.}
\label{fig:climate-trajectories}
\end{figure}

Stages 1--4 successively introduce tas, pr, pr90, and the diurnal temperature range (DTR, labeled ``diurnal'' in the source). Figure~\ref{fig:climate-trajectories} shows all four metrics for each target. NRMSEs and NRMSEg denote spatial and global NRMSE; lower is better for every metric. Total is reproduced as supplied, rather than reconstructed from rounded component values.
Source Total entries for unseen targets are sometimes zero-filled; these are treated as unavailable, shown as dashes in the tables, and excluded from plots and rankings. All observed values retain two decimals. The supplied results contain no repeated-run uncertainty estimates.

For climate-projection CL, we measure forgetting relative to the best performance achieved before the final adaptation stage, rather than the performance immediately after task acquisition. This definition accounts for intermediate improvements during continual adaptation and measures the degradation from the best previously attained performance. Let $E_{i,m}^{(t)}$ denote the error of response target $r_i$ under metric (m) after adaptation through stage (t). We define the best pre-final-stage error for each previously acquired target as

\begin{equation}
    E_{i,m}^{\star} =
\min_{t\in{i,\ldots,K-1}} E_{i,m}^{(t)},
\quad i=1,\ldots,K-1.
\end{equation}

The relative forgetting for metric (m) is then computed as

\begin{equation}
F_m =
\frac{100}{K-1}
\sum_{i=1}^{K-1}
\frac{E_{i,m}^{(K)}-E_{i,m}^{\star}}
{E_{i,m}^{\star}}.
\end{equation}

Here, (K) denotes the total number of tasks, and the final newly acquired target is excluded because no pre-final-stage performance is available for it. We apply this definition independently to spatial NRMSE, global NRMSE, Total NRMSE, and RMSE, and average the relative degradation across the three previously acquired response targets.

\clearpage

\begin{table}[!p]
\centering
\caption{Complete NRMSEs results for climate-projection continual learning (lower is better). Stages 1--4 introduce tas, pr, pr90, and DTR, respectively. Dashes indicate targets not yet observed. Bold marks the best continual result for the same stage and target, including ties at two-decimal precision; joint training is excluded from this ranking.}
\label{tab:climate-stages-nrmses}
\small
\setlength{\tabcolsep}{5pt}
\renewcommand{\arraystretch}{1.0}
\begin{tabular*}{\linewidth}{@{\extracolsep{\fill}}llrrrr}
\toprule
Method & Stage & tas & pr & pr90 & DTR \\
\midrule
Joint training & Offline & 0.13 & 4.48 & 5.20 & 8.31 \\
\midrule
Finetune & 1 & 0.19 & -- & -- & -- \\
 & 2 & 1.12 & \textbf{3.95} & -- & -- \\
 & 3 & 1.24 & 15.24 & 4.65 & -- \\
 & 4 & 1.18 & 9.84 & 9.64 & 8.44 \\
\midrule
EWC & 1 & \textbf{0.11} & -- & -- & -- \\
 & 2 & 1.12 & 4.52 & -- & -- \\
 & 3 & 1.23 & 13.96 & 5.18 & -- \\
 & 4 & 1.18 & 9.81 & 9.80 & 8.44 \\
\midrule
L2P & 1 & 0.28 & -- & -- & -- \\
 & 2 & 1.14 & 7.01 & -- & -- \\
 & 3 & 1.15 & 6.14 & 8.07 & -- \\
 & 4 & 1.14 & 8.14 & 9.37 & 16.16 \\
\midrule
DualPrompt & 1 & 0.60 & -- & -- & -- \\
 & 2 & 1.18 & 7.89 & -- & -- \\
 & 3 & 1.15 & 6.27 & 8.12 & -- \\
 & 4 & 1.17 & 8.80 & 9.56 & 10.52 \\
\midrule
CODA-Prompt & 1 & 0.20 & -- & -- & -- \\
 & 2 & 1.05 & \textbf{3.95} & -- & -- \\
 & 3 & 1.27 & 14.01 & \textbf{4.58} & -- \\
 & 4 & 1.16 & 9.31 & 9.40 & \textbf{7.75} \\
\midrule
SimpleCIL & 1 & 0.68 & -- & -- & -- \\
 & 2 & 0.68 & 6.05 & -- & -- \\
 & 3 & 0.68 & 6.05 & 6.90 & -- \\
 & 4 & 0.68 & \textbf{6.05} & \textbf{6.90} & 13.82 \\
\midrule
CPrompt & 1 & 0.57 & -- & -- & -- \\
 & 2 & 0.76 & 7.64 & -- & -- \\
 & 3 & 0.83 & 7.04 & 8.20 & -- \\
 & 4 & 0.82 & 8.41 & 9.32 & 15.70 \\
\midrule
SD-LoRA & 1 & 0.12 & -- & -- & -- \\
 & 2 & 1.13 & 4.95 & -- & -- \\
 & 3 & 1.21 & 12.00 & 5.27 & -- \\
 & 4 & 1.20 & 10.36 & 9.95 & 11.76 \\
\midrule
InfLoRA & 1 & 0.82 & -- & -- & -- \\
 & 2 & 1.13 & 7.22 & -- & -- \\
 & 3 & 1.11 & \textbf{5.36} & 7.83 & -- \\
 & 4 & 1.14 & 8.59 & 9.57 & 20.38 \\
\midrule
GUST (Ours) & 1 & 0.21 & -- & -- & -- \\
 & 2 & \textbf{0.38} & 6.52 & -- & -- \\
 & 3 & \textbf{0.26} & 6.07 & 7.27 & -- \\
 & 4 & \textbf{0.57} & 7.23 & 8.05 & 11.44 \\
\bottomrule
\end{tabular*}
\end{table}

\clearpage

\begin{table}[!p]
\centering
\caption{Complete NRMSEg results for climate-projection continual learning (lower is better). Stages 1--4 introduce tas, pr, pr90, and DTR, respectively. Dashes indicate targets not yet observed. Bold marks the best continual result for the same stage and target, including ties at two-decimal precision; joint training is excluded from this ranking.}
\label{tab:climate-stages-nrmseg}
\small
\setlength{\tabcolsep}{5pt}
\renewcommand{\arraystretch}{1.0}
\begin{tabular*}{\linewidth}{@{\extracolsep{\fill}}llrrrr}
\toprule
Method & Stage & tas & pr & pr90 & DTR \\
\midrule
Joint training & Offline & 0.07 & 0.25 & 0.35 & 1.94 \\
\midrule
Finetune & 1 & 0.14 & -- & -- & -- \\
 & 2 & 0.97 & 0.17 & -- & -- \\
 & 3 & 0.93 & 1.12 & \textbf{0.28} & -- \\
 & 4 & 1.01 & 1.38 & 1.17 & 1.32 \\
\midrule
EWC & 1 & \textbf{0.04} & -- & -- & -- \\
 & 2 & 0.97 & 0.17 & -- & -- \\
 & 3 & 0.94 & 0.80 & 0.36 & -- \\
 & 4 & 1.01 & 1.49 & 1.21 & 1.72 \\
\midrule
L2P & 1 & 0.16 & -- & -- & -- \\
 & 2 & 1.00 & 1.09 & -- & -- \\
 & 3 & 1.00 & 1.05 & 1.04 & -- \\
 & 4 & 0.99 & 0.74 & 0.91 & 2.43 \\
\midrule
DualPrompt & 1 & 0.48 & -- & -- & -- \\
 & 2 & 1.03 & 2.10 & -- & -- \\
 & 3 & 1.00 & 1.08 & 1.05 & -- \\
 & 4 & 1.01 & 1.40 & 1.18 & 1.35 \\
\midrule
CODA-Prompt & 1 & 0.17 & -- & -- & -- \\
 & 2 & 0.89 & 0.44 & -- & -- \\
 & 3 & 0.96 & 0.28 & 0.39 & -- \\
 & 4 & 0.99 & 0.75 & 0.90 & \textbf{0.74} \\
\midrule
SimpleCIL & 1 & 0.59 & -- & -- & -- \\
 & 2 & 0.59 & 0.74 & -- & -- \\
 & 3 & 0.59 & 0.74 & 0.75 & -- \\
 & 4 & 0.59 & 0.74 & 0.75 & 1.29 \\
\midrule
CPrompt & 1 & 0.46 & -- & -- & -- \\
 & 2 & 0.58 & 2.78 & -- & -- \\
 & 3 & 0.62 & 2.74 & 1.72 & -- \\
 & 4 & 0.63 & 1.43 & 1.19 & 1.55 \\
\midrule
SD-LoRA & 1 & 0.06 & -- & -- & -- \\
 & 2 & 0.99 & 0.71 & -- & -- \\
 & 3 & 0.95 & 0.34 & 0.51 & -- \\
 & 4 & 1.02 & 1.91 & 1.39 & 3.84 \\
\midrule
InfLoRA & 1 & 0.72 & -- & -- & -- \\
 & 2 & 0.99 & 0.88 & -- & -- \\
 & 3 & 0.97 & \textbf{0.23} & 0.70 & -- \\
 & 4 & 1.00 & 1.04 & 1.03 & 1.09 \\
\midrule
GUST (Ours) & 1 & 0.14 & -- & -- & -- \\
 & 2 & \textbf{0.28} & \textbf{0.14} & -- & -- \\
 & 3 & \textbf{0.20} & 0.31 & 0.31 & -- \\
 & 4 & \textbf{0.48} & \textbf{0.63} & \textbf{0.56} & 0.77 \\
\bottomrule
\end{tabular*}
\end{table}

\clearpage

\begin{table}[!p]
\centering
\caption{Complete Total results for climate-projection continual learning (lower is better). Stages 1--4 introduce tas, pr, pr90, and DTR, respectively. Dashes indicate targets not yet observed. Bold marks the best continual result for the same stage and target, including ties at two-decimal precision; joint training is excluded from this ranking.}
\label{tab:climate-stages-total}
\small
\setlength{\tabcolsep}{5pt}
\renewcommand{\arraystretch}{1.0}
\begin{tabular*}{\linewidth}{@{\extracolsep{\fill}}llrrrr}
\toprule
Method & Stage & tas & pr & pr90 & DTR \\
\midrule
Joint training & Offline & 0.46 & 5.74 & 6.93 & 18.01 \\
\midrule
Finetune & 1 & 0.87 & -- & -- & -- \\
 & 2 & 5.95 & \textbf{4.80} & -- & -- \\
 & 3 & 5.88 & 20.83 & \textbf{6.06} & -- \\
 & 4 & 6.22 & 16.77 & 15.48 & 15.03 \\
\midrule
EWC & 1 & \textbf{0.33} & -- & -- & -- \\
 & 2 & 5.96 & 5.35 & -- & -- \\
 & 3 & 5.92 & 17.94 & 6.97 & -- \\
 & 4 & 6.24 & 17.25 & 15.87 & 17.03 \\
\midrule
L2P & 1 & 1.05 & -- & -- & -- \\
 & 2 & 6.13 & 12.48 & -- & -- \\
 & 3 & 6.13 & 11.39 & 13.26 & -- \\
 & 4 & 6.07 & 11.84 & 13.94 & 28.32 \\
\midrule
DualPrompt & 1 & 2.98 & -- & -- & -- \\
 & 2 & 6.33 & 18.39 & -- & -- \\
 & 3 & 6.14 & 11.68 & 13.37 & -- \\
 & 4 & 6.21 & 15.82 & 15.47 & 17.25 \\
\midrule
CODA-Prompt & 1 & 1.03 & -- & -- & -- \\
 & 2 & 5.49 & 6.15 & -- & -- \\
 & 3 & 6.09 & 15.41 & 6.50 & -- \\
 & 4 & 6.09 & 13.07 & 13.91 & \textbf{11.45} \\
\midrule
SimpleCIL & 1 & 3.65 & -- & -- & -- \\
 & 2 & 3.65 & 9.76 & -- & -- \\
 & 3 & 3.65 & 9.76 & 10.67 & -- \\
 & 4 & 3.65 & \textbf{9.76} & \textbf{10.67} & 20.25 \\
\midrule
CPrompt & 1 & 2.89 & -- & -- & -- \\
 & 2 & 3.67 & 21.56 & -- & -- \\
 & 3 & 3.92 & 20.75 & 16.79 & -- \\
 & 4 & 3.99 & 15.59 & 15.26 & 23.44 \\
\midrule
SD-LoRA & 1 & 0.41 & -- & -- & -- \\
 & 2 & 6.06 & 8.52 & -- & -- \\
 & 3 & 5.97 & 13.70 & 7.83 & -- \\
 & 4 & 6.32 & 19.92 & 16.89 & 30.94 \\
\midrule
InfLoRA & 1 & 4.41 & -- & -- & -- \\
 & 2 & 6.09 & 11.60 & -- & -- \\
 & 3 & 5.96 & \textbf{6.49} & 11.32 & -- \\
 & 4 & 6.12 & 13.77 & 14.74 & 25.84 \\
\midrule
GUST (Ours) & 1 & 0.89 & -- & -- & -- \\
 & 2 & \textbf{1.81} & 7.20 & -- & -- \\
 & 3 & \textbf{1.25} & 7.64 & 8.80 & -- \\
 & 4 & \textbf{2.98} & 10.37 & 10.86 & 15.31 \\
\bottomrule
\end{tabular*}
\end{table}

\clearpage

\begin{table}[!p]
\centering
\caption{Complete RMSE results for climate-projection continual learning (lower is better). Stages 1--4 introduce tas, pr, pr90, and DTR, respectively. Dashes indicate targets not yet observed. Bold marks the best continual result for the same stage and target, including ties at two-decimal precision; joint training is excluded from this ranking.}
\label{tab:climate-stages-rmse}
\small
\setlength{\tabcolsep}{5pt}
\renewcommand{\arraystretch}{1.0}
\begin{tabular*}{\linewidth}{@{\extracolsep{\fill}}llrrrr}
\toprule
Method & Stage & tas & pr & pr90 & DTR \\
\midrule
Joint training & Offline & 0.39 & 0.57 & 1.62 & 0.15 \\
\midrule
Finetune & 1 & 0.49 & -- & -- & -- \\
 & 2 & 2.35 & \textbf{0.57} & -- & -- \\
 & 3 & 2.59 & 1.13 & 1.63 & -- \\
 & 4 & 2.47 & 0.83 & 2.11 & \textbf{0.15} \\
\midrule
EWC & 1 & \textbf{0.37} & -- & -- & -- \\
 & 2 & 2.35 & \textbf{0.57} & -- & -- \\
 & 3 & 2.56 & 1.05 & \textbf{1.62} & -- \\
 & 4 & 2.47 & 0.82 & 2.10 & \textbf{0.15} \\
\midrule
L2P & 1 & 0.64 & -- & -- & -- \\
 & 2 & 2.38 & 0.67 & -- & -- \\
 & 3 & 2.40 & 0.64 & 1.90 & -- \\
 & 4 & 2.37 & 0.73 & 2.05 & 0.23 \\
\midrule
DualPrompt & 1 & 1.27 & -- & -- & -- \\
 & 2 & 2.45 & 0.72 & -- & -- \\
 & 3 & 2.40 & 0.64 & 1.90 & -- \\
 & 4 & 2.43 & 0.76 & 2.07 & 0.17 \\
\midrule
CODA-Prompt & 1 & 0.51 & -- & -- & -- \\
 & 2 & 2.20 & \textbf{0.57} & -- & -- \\
 & 3 & 2.64 & 1.06 & \textbf{1.62} & -- \\
 & 4 & 2.42 & 0.80 & 2.08 & \textbf{0.15} \\
\midrule
SimpleCIL & 1 & 1.44 & -- & -- & -- \\
 & 2 & 1.44 & 0.65 & -- & -- \\
 & 3 & 1.44 & 0.65 & 1.82 & -- \\
 & 4 & 1.44 & 0.65 & 1.82 & 0.21 \\
\midrule
CPrompt & 1 & 1.23 & -- & -- & -- \\
 & 2 & 1.60 & 0.72 & -- & -- \\
 & 3 & 1.75 & 0.69 & 1.95 & -- \\
 & 4 & 1.73 & 0.75 & 2.08 & 0.23 \\
\midrule
SD-LoRA & 1 & 0.38 & -- & -- & -- \\
 & 2 & 2.36 & 0.59 & -- & -- \\
 & 3 & 2.52 & 0.94 & \textbf{1.62} & -- \\
 & 4 & 2.51 & 0.84 & 2.12 & 0.18 \\
\midrule
InfLoRA & 1 & 1.72 & -- & -- & -- \\
 & 2 & 2.37 & 0.68 & -- & -- \\
 & 3 & 2.33 & 0.60 & 1.87 & -- \\
 & 4 & 2.38 & 0.75 & 2.07 & 0.28 \\
\midrule
GUST (Ours) & 1 & 0.50 & -- & -- & -- \\
 & 2 & \textbf{0.83} & 0.60 & -- & -- \\
 & 3 & \textbf{0.59} & \textbf{0.58} & 1.66 & -- \\
 & 4 & \textbf{1.23} & \textbf{0.64} & \textbf{1.75} & 0.17 \\
\bottomrule
\end{tabular*}
\end{table}

\clearpage

\section{Additional Experimental Analyses}
\label{app:additional-analyses}

\subsection{Baseline Adaptation Details}
\label{app:baseline-details}

Table~\ref{tab:baseline-details} summarizes the adaptation protocols, trainable parameter counts, and learning rates used for the variable-CL implementations. Paired learning rates denote the base-stage and subsequent-stage values, respectively; a single value is used at every stage.

\begin{table*}[t]
\centering
\caption{\textbf{Baseline implementation on ClimaX.} Trainable parameter counts include all tensors with \texttt{requires\_grad=True}, including shared-decoder or masked output-layer tensors. Learning rates are configured values before scheduling.}
\label{tab:baseline-details}
\small
\renewcommand{\arraystretch}{1.12}
\resizebox{\textwidth}{!}{
\begin{tabular}{lccp{9.0cm}}
\toprule
Method & Trainable parameters & Learning rate & Adaptation to regression \\
\midrule
L2P & \rev{2.450 M} & \rev{$5\times10^{-7}/1\times10^{-6}$} & \rev{Retrieve input-token prompts from a learned pool; train prompts, keys, and the shared forecasting decoder.} \\
DualPrompt & \rev{2.363 M} & \rev{$5\times10^{-7}/1\times10^{-6}$} & \rev{Combine global and expert token prompts while training a shared forecasting decoder.} \\
CODA-Prompt & \rev{3.320 M} & \rev{$1.875\times10^{-3}/1\times10^{-6}$} & \rev{Compose token prompts using learned keys and attention vectors; train the shared forecasting decoder.} \\
CPrompt & \rev{2.404 M} & \rev{$1\times10^{-3}$} & \rev{Use task-specific prompts and a shared decoder; random-prompt supervision and prediction consistency use MSE on forecast fields.} \\
InfLoRA & \rev{0.328 M} & \rev{$1\times10^{-3}$} & \rev{Freeze SVD-initialized $A$ factors and train rank-8 $Q/V$ $B$ factors; mask output-layer gradients to the current forecast variable.} \\
SD-LoRA & \rev{0.524 M} & \rev{$1\times10^{-3}$} & \rev{Train the current rank-10 $Q/V$ adapter and cumulative mixing coefficients; update the current variable's output rows.} \\
GUST & \rev{0.530 M} & \rev{$1\times10^{-3}$} & \rev{Train rank-10 $Q/V$ adapters, geometry keys, and graph-score coefficients; use variable-specific two-hop routing and masked output-layer gradients.} \\
\bottomrule
\end{tabular}}
\end{table*}

\rev{All methods freeze the pretrained backbone and use latitude-weighted MSE for forecasting, supplemented by method-specific auxiliary losses. Prompt-based methods prepend learnable prompts to the spatial token sequence after variable aggregation and positional and lead-time embedding and before the Transformer encoder; CPrompt additionally inserts prompts at an intermediate encoder layer.}

\subsection{\rev{Regional Retention Across Methods}}

\rev{Table~\ref{tab:regional-forgetting-summary} reports the mean relative wRMSE change from acquisition to the final stage for the five previously acquired regions. For each region, the relative change is first computed for each of the five variables and then averaged across variables and regions. Negative values indicate improvement relative to acquisition.}

\begin{table}[t]
\centering
\caption{\rev{\textbf{Mean relative wRMSE change (\%) across the five previously acquired regions} from acquisition to the final stage.}}
\label{tab:regional-forgetting-summary}
\small
\begin{tabular}{lr}
\toprule
Method & Mean wRMSE change (\%) $\downarrow$ \\
\midrule
Finetuning & \rev{$-0.55$} \\
EWC & \rev{$4.94$} \\
L2P & \rev{$32.66$} \\
DualPrompt & \rev{$34.40$} \\
CODA-Prompt & \rev{$31.90$} \\
SimpleCIL & \rev{$0.00$} \\
CPrompt & \rev{$56.30$} \\
SD-LoRA & \rev{$66.92$} \\
InfLoRA & \rev{$20.66$} \\
GUST & \rev{$6.03$} \\
\bottomrule
\end{tabular}
\end{table}

\subsection{\rev{Graph-Term Ablations and Simplex-Router Comparison}}

\rev{Table~\ref{tab:graph-term-ablation} isolates the relation prior ($R$), online utility ($U$), and interference ($I$), and compares GUST with a directly learned simplex adapter mixture. The trainable parameter budgets differ by approximately $0.4\%$.}

\begin{table*}[t]
\centering
\caption{\rev{\textbf{Graph-term ablations and parameter-matched learned simplex adapter mixture} after the final stage of variable CL. Lower wRMSE and higher ACC are better.}}
\label{tab:graph-term-ablation}
\scriptsize
\setlength{\tabcolsep}{3.2pt}
\renewcommand{\arraystretch}{1.12}
\resizebox{\textwidth}{!}{
\begin{tabular}{l r rr rr rr rr rr}
\toprule
Variant & Trainable params. (M) &
\multicolumn{2}{c}{$Z_{500}$} &
\multicolumn{2}{c}{$U_{10}$} &
\multicolumn{2}{c}{$V_{10}$} &
\multicolumn{2}{c}{$T_{850}$} &
\multicolumn{2}{c}{$T_{2m}$} \\
\cmidrule(lr){3-4}\cmidrule(lr){5-6}\cmidrule(lr){7-8}\cmidrule(lr){9-10}\cmidrule(lr){11-12}
& & wRMSE & ACC & wRMSE & ACC & wRMSE & ACC & wRMSE & ACC & wRMSE & ACC \\
\midrule
Learned Simplex Adapter Mixture & \rev{1.638} & \rev{429.50} & \rev{0.91} & \rev{2.84} & \rev{0.74} & \rev{2.84} & \rev{0.75} & \rev{2.38} & \rev{0.88} & \rev{1.51} & \rev{0.96} \\
GUST without $R$ & \rev{1.644} & \rev{379.01} & \rev{0.95} & \rev{2.67} & \rev{0.77} & \rev{2.66} & \rev{0.78} & \rev{2.11} & \rev{0.91} & \rev{1.60} & \rev{0.95} \\
GUST without $U$ & \rev{1.644} & \rev{331.96} & \rev{0.95} & \rev{2.47} & \rev{0.81} & \rev{2.51} & \rev{0.80} & \rev{1.82} & \rev{0.93} & \rev{1.77} & \rev{0.94} \\
GUST without $I$ & \rev{1.644} & \rev{322.00} & \rev{0.95} & \rev{2.45} & \rev{0.82} & \rev{2.48} & \rev{0.81} & \rev{1.77} & \rev{0.94} & \rev{1.56} & \rev{0.95} \\
GUST & \rev{1.644} & \rev{\textbf{315.64}} & \rev{\textbf{0.95}} & \rev{\textbf{2.41}} & \rev{\textbf{0.82}} & \rev{\textbf{2.44}} & \rev{\textbf{0.81}} & \rev{\textbf{1.75}} & \rev{\textbf{0.94}} & \rev{1.55} & \rev{0.95} \\
\bottomrule
\end{tabular}}
\end{table*}

\subsection{\rev{Robustness to Task Order and Random Seeds}}

\rev{Table~\ref{tab:task-order-robustness} reports final-stage performance under the original, reversed, and shuffled variable orders. The reversed order is $T_{2m}\rightarrow T_{850}\rightarrow V_{10}\rightarrow U_{10}\rightarrow Z_{500}$; the shuffled order is $U_{10}\rightarrow T_{2m}\rightarrow T_{850}\rightarrow V_{10}\rightarrow Z_{500}$.}

\begin{table}[!ht]
\centering
\caption{\rev{\textbf{Task-order robustness in variable CL.} Results are reported after the final stage; the original-order results use seed 42.}}
\label{tab:task-order-robustness}
\small
\renewcommand{\arraystretch}{1.12}
\resizebox{\textwidth}{!}{\begin{tabular}{llrrrr}
\toprule
Order & Method & Relative wRMSE $\downarrow$ & Forgetting wRMSE (\%) $\downarrow$ & Relative ACC $\uparrow$ & Forgetting ACC (\%) $\downarrow$ \\
\midrule
Original & Finetuning & \rev{1.2804} & \rev{39.55} & \rev{0.9513} & \rev{7.27} \\
Original & Learned Simplex Adapter Mixture & \rev{1.3430} & \rev{38.84} & \rev{0.9283} & \rev{8.26} \\
Original & GUST & \rev{\textbf{1.1021}} & \rev{\textbf{9.67}} & \rev{\textbf{0.9803}} & \rev{\textbf{1.42}} \\
\midrule
Reversed & Finetuning & \rev{2.4004} & \rev{148.17} & \rev{0.7182} & \rev{30.99} \\
Reversed & Learned Simplex Adapter Mixture & \rev{1.1860} & \rev{22.42} & \rev{0.9672} & \rev{3.81} \\
Reversed & GUST & \rev{\textbf{1.1206}} & \rev{\textbf{14.26}} & \rev{\textbf{0.9819}} & \rev{\textbf{1.65}} \\
\midrule
Shuffled & Finetuning & \rev{1.6160} & \rev{74.15} & \rev{0.8911} & \rev{11.58} \\
Shuffled & Learned Simplex Adapter Mixture & \rev{1.1877} & \rev{22.68} & \rev{0.9671} & \rev{3.81} \\
Shuffled & GUST & \rev{\textbf{1.0931}} & \rev{\textbf{7.29}} & \rev{\textbf{0.9824}} & \rev{\textbf{0.87}} \\
\bottomrule
\end{tabular}}
\end{table}

\rev{Table~\ref{tab:seed-variability} summarizes the mean and standard deviation over three random seeds (42, 3407, and 2026).}

\begin{table}[t]
\centering
\caption{\rev{\textbf{Mean $\pm$ standard deviation over three seeds} after the final stage of variable CL.}}
\label{tab:seed-variability}
\small
\resizebox{\linewidth}{!}{
\begin{tabular}{lrrrr}
\toprule
Method & Relative wRMSE $\downarrow$ & Forgetting wRMSE (\%) $\downarrow$ & Relative ACC $\uparrow$ & Forgetting ACC (\%) $\downarrow$ \\
\midrule
Finetune & \rev{$1.42\pm0.01$} & \rev{$40.08\pm0.81$} & \rev{$0.92\pm0.01$} & \rev{$8.55\pm0.29$} \\
Learned Simplex Adapter Mixture & \rev{$1.34\pm0.01$} & \rev{$39.19\pm1.35$} & \rev{$0.93\pm0.00$} & \rev{$8.36\pm0.42$} \\
GUST & \rev{\textbf{$1.10\pm0.01$}} & \rev{\textbf{$8.79\pm1.11$}} & \rev{\textbf{$0.98\pm0.00$}} & \rev{\textbf{$1.52\pm0.17$}} \\
\bottomrule
\end{tabular}}
\end{table}

\subsection{\rev{Directional Transfer and Two-Hop Routing}}

\rev{For each of the 20 directed source-to-target pairs, we remove the corresponding transfer paths while keeping the other routing components unchanged. A positive value in Table~\ref{tab:directional-transfer} indicates that removing the path increases target wRMSE.}

\begin{table}[!ht]
\centering
\caption{\rev{\textbf{Directional transfer contribution.} Each cell reports the relative wRMSE increase (\%) after removing the corresponding source-to-target paths; parentheses give approximate simultaneous 95\% cluster-bootstrap confidence intervals across the 20 directions.}}
\label{tab:directional-transfer}
\scriptsize
\setlength{\tabcolsep}{4pt}
\renewcommand{\arraystretch}{1.12}
\resizebox{\textwidth}{!}{\begin{tabular}{lccccc}
\toprule
Source $\backslash$ Target & $Z_{500}$ & $U_{10}$ & $V_{10}$ & $T_{850}$ & $T_{2m}$ \\
\midrule
$Z_{500}$ & -- & \rev{$+0.77\%$ [0.29, 1.26]} & \rev{$+1.07\%$ [0.17, 1.97]} & \rev{$+2.84\%$ [1.98, 3.71]} & \rev{\textbf{$+12.15\%$} [8.86, 15.43]} \\
$U_{10}$ & \rev{$+2.54\%$ [1.18, 3.90]} & -- & \rev{$+0.79\%$ [$-0.05$, 1.62]} & \rev{$+4.40\%$ [3.29, 5.51]} & \rev{\textbf{$+14.60\%$} [10.64, 18.55]} \\
$V_{10}$ & \rev{$+1.87\%$ [0.64, 3.10]} & \rev{$+1.21\%$ [0.64, 1.78]} & -- & \rev{$+3.23\%$ [2.25, 4.20]} & \rev{\textbf{$+9.49\%$} [6.40, 12.57]} \\
$T_{850}$ & \rev{$+0.58\%$ [$-0.46$, 1.62]} & \rev{$+0.61\%$ [0.14, 1.09]} & \rev{$+0.67\%$ [$-0.22$, 1.56]} & -- & \rev{\textbf{$+7.48\%$} [5.04, 9.93]} \\
$T_{2m}$ & \rev{$+0.11\%$ [$-1.08$, 1.30]} & \rev{$+0.62\%$ [0.07, 1.18]} & \rev{$+0.84\%$ [$-0.17$, 1.84]} & \rev{$+2.30\%$ [1.30, 3.30]} & -- \\
\bottomrule
\end{tabular}}
\end{table}

\rev{Table~\ref{tab:bidirectional-transfer} compares the two directions within each task pair. The difference is calculated as the contribution from $A$ to $B$ minus that from $B$ to $A$, in percentage points (pp).}

\begin{table}[t]
\centering
\caption{\rev{\textbf{Bidirectional transfer contribution comparison.}}}
\label{tab:bidirectional-transfer}
\small
\begin{tabular}{lrrr}
\toprule
Task pair & $A\rightarrow B$ (\%) & $B\rightarrow A$ (\%) & Difference (pp) \\
\midrule
$Z_{500}\leftrightarrow U_{10}$ & \rev{0.77} & \rev{2.54} & \rev{$-1.77$} \\
$Z_{500}\leftrightarrow V_{10}$ & \rev{1.07} & \rev{1.87} & \rev{$-0.80$} \\
$Z_{500}\leftrightarrow T_{850}$ & \rev{2.84} & \rev{0.58} & \rev{$+2.26$} \\
$Z_{500}\leftrightarrow T_{2m}$ & \rev{12.15} & \rev{0.11} & \rev{\textbf{$+12.04$}} \\
$U_{10}\leftrightarrow V_{10}$ & \rev{0.79} & \rev{1.21} & \rev{$-0.42$} \\
$U_{10}\leftrightarrow T_{850}$ & \rev{4.40} & \rev{0.61} & \rev{$+3.79$} \\
$U_{10}\leftrightarrow T_{2m}$ & \rev{14.60} & \rev{0.62} & \rev{\textbf{$+13.98$}} \\
$V_{10}\leftrightarrow T_{850}$ & \rev{3.23} & \rev{0.67} & \rev{$+2.56$} \\
$V_{10}\leftrightarrow T_{2m}$ & \rev{9.49} & \rev{0.84} & \rev{$+8.65$} \\
$T_{850}\leftrightarrow T_{2m}$ & \rev{7.48} & \rev{2.30} & \rev{$+5.18$} \\
\bottomrule
\end{tabular}
\end{table}

\rev{Table~\ref{tab:two-hop-routing-mass} reports the target-specific two-hop routing masses. Values are scaled by 100 for readability and are not percentages or discrete selection frequencies.}

\begin{table}[!ht]
\centering
\caption{\rev{\textbf{Target-specific two-hop routing mass} across source-intermediary paths.}}
\label{tab:two-hop-routing-mass}
\scriptsize
\setlength{\tabcolsep}{4pt}
\renewcommand{\arraystretch}{1.05}
\begin{tabular}{llrrrrr}
\toprule
Target & Source $\backslash$ Intermediary & $Z_{500}$ & $U_{10}$ & $V_{10}$ & $T_{850}$ & $T_{2m}$ \\
\midrule
$Z_{500}$ & $Z_{500}$ & -- & -- & -- & -- & -- \\
$Z_{500}$ & $U_{10}$ & -- & -- & \rev{2.69} & \rev{1.79} & \rev{1.88} \\
$Z_{500}$ & $V_{10}$ & -- & \rev{2.37} & -- & \rev{1.93} & \rev{1.86} \\
$Z_{500}$ & $T_{850}$ & -- & \rev{1.98} & \rev{2.01} & -- & \rev{1.78} \\
$Z_{500}$ & $T_{2m}$ & -- & \rev{1.97} & \rev{2.00} & \rev{1.73} & -- \\
\midrule
$U_{10}$ & $Z_{500}$ & -- & -- & \rev{1.53} & \rev{1.51} & \rev{1.51} \\
$U_{10}$ & $U_{10}$ & -- & -- & -- & -- & -- \\
$U_{10}$ & $V_{10}$ & \rev{1.64} & -- & -- & \rev{1.85} & \rev{1.80} \\
$U_{10}$ & $T_{850}$ & \rev{1.38} & -- & \rev{1.95} & -- & \rev{1.72} \\
$U_{10}$ & $T_{2m}$ & \rev{1.37} & -- & \rev{1.93} & \rev{1.66} & -- \\
\midrule
$V_{10}$ & $Z_{500}$ & -- & \rev{1.82} & -- & \rev{1.51} & \rev{1.50} \\
$V_{10}$ & $U_{10}$ & \rev{1.55} & -- & -- & \rev{1.73} & \rev{1.81} \\
$V_{10}$ & $V_{10}$ & -- & -- & -- & -- & -- \\
$V_{10}$ & $T_{850}$ & \rev{1.32} & \rev{2.18} & -- & -- & \rev{1.72} \\
$V_{10}$ & $T_{2m}$ & \rev{1.31} & \rev{2.18} & -- & \rev{1.66} & -- \\
\midrule
$T_{850}$ & $Z_{500}$ & -- & \rev{1.42} & \rev{1.47} & -- & \rev{1.54} \\
$T_{850}$ & $U_{10}$ & \rev{1.83} & -- & \rev{2.49} & -- & \rev{1.86} \\
$T_{850}$ & $V_{10}$ & \rev{1.86} & \rev{2.06} & -- & -- & \rev{1.85} \\
$T_{850}$ & $T_{850}$ & -- & -- & -- & -- & -- \\
$T_{850}$ & $T_{2m}$ & \rev{1.55} & \rev{1.72} & \rev{1.84} & -- & -- \\
\midrule
$T_{2m}$ & $Z_{500}$ & -- & \rev{1.51} & \rev{1.44} & \rev{1.59} & -- \\
$T_{2m}$ & $U_{10}$ & \rev{1.84} & -- & \rev{2.44} & \rev{1.83} & -- \\
$T_{2m}$ & $V_{10}$ & \rev{1.87} & \rev{2.18} & -- & \rev{1.96} & -- \\
$T_{2m}$ & $T_{850}$ & \rev{1.57} & \rev{1.82} & \rev{1.81} & -- & -- \\
$T_{2m}$ & $T_{2m}$ & -- & -- & -- & -- & -- \\
\bottomrule
\end{tabular}

\vspace{2pt}
\begin{minipage}{0.96\textwidth}
\footnotesize
\rev{Each entry is $100\times\rho P[\mathrm{target},\mathrm{intermediary}]P[\mathrm{intermediary},\mathrm{source}]$, rounded to two decimal places. Only paths with three distinct source, intermediary, and target variables are included. Dashes denote excluded paths, not zero weights.}
\end{minipage}
\end{table}


\end{document}